\documentclass{article}
\usepackage{iclr2027_conference,times}

\usepackage{amsmath,amsfonts,bm}

\def\eqref#1{equation~\ref{#1}}

\def\1{\bm{1}}

\DeclareMathAlphabet{\mathsfit}{\encodingdefault}{\sfdefault}{m}{sl}
\SetMathAlphabet{\mathsfit}{bold}{\encodingdefault}{\sfdefault}{bx}{n}

\newcommand{\E}{\mathbb{E}}

\newcommand{\Var}{\mathrm{Var}}

\usepackage{microtype}
\usepackage{booktabs}
\usepackage{multirow}
\usepackage{longtable}
\usepackage{algorithm}
\usepackage{algpseudocode}
\usepackage{graphicx}
\usepackage{xcolor}
\usepackage[normalem]{ulem}
\usepackage{url}
\usepackage{hyperref}
\usepackage{adjustbox}
\usepackage{enumitem}
\usepackage{tikz}
\usetikzlibrary{arrows.meta,positioning,fit,backgrounds}

\definecolor{linkblue}{rgb}{0.0,0.0,0.5}
\hypersetup{colorlinks=true,citecolor=linkblue,linkcolor=linkblue,urlcolor=linkblue}

\newcommand{\method}{\textup{\textsc{Titrate}}}
\newcommand{\fluid}{\textup{\textsc{Fluid}}}
\newcommand{\atlas}{\textup{\textsc{Atlas}}}
\newcommand{\ptairt}{\textup{\textsc{PTA-IRT}}}
\newcommand{\se}{\operatorname{SE}}
\definecolor{revblue}{rgb}{0,0,0}
\newcommand{\rev}[1]{#1}
\title{\method: Evaluating LLM Agents with Fewer Executions}
\author{Junda He$^{1}$, Zhensu Sun$^{1}$, Yuling Shi$^{2}$, Zhou Yang$^{3}$, David Lo$^{1}$\\
$^{1}$Singapore Management University, Singapore\quad $^{2}$Shanghai Jiao Tong University, China\\
$^{3}$University of Alberta, Canada}

\iclrfinalcopy

\newif\ifshort
\shorttrue

\begin{document}
\maketitle

\begin{abstract}
How many more tasks we ought to run in evaluating a large language model agent depends, among other things, on what we mean by an accurate score. On SWE-bench Verified one can be off by twenty successes and still be within four percentage points of the full score. On CORE-bench Hard an error of two successes is already too large. We give the evaluator a choice of tolerance, in points, and let the number of tasks vary. Our procedure, \method, selects tasks successively. To decide when to stop we replay the procedure on earlier agents for which we know the answers to all the tasks, and use the errors we made on these agents to calibrate our predictions. There are relatively few such agents. We regularize the task parameters and give an alternative, randomized procedure which can dispense with the historical records altogether. A separate conformal version gives a formal risk bound. In comparisons with six baselines on six benchmarks, the largest reduction in mean absolute error over an adaptive baseline at equal budget was 30\%. At a tolerance of four points we aimed for 95\% coverage and obtained 91--97\% across benchmarks on random splits, compared with as little as 73\% for the strongest adaptive baseline. Where the benchmark calls for several attempts per task, we make one complete pass and decide which tasks warrant another attempt. This took about 20\% fewer runs than repeating the tasks uniformly for much the same error.
\end{abstract}

\section{Introduction}
\label{sec:introduction}

Of the 445 runs prescribed for an evaluation on Terminal-Bench 2.0~\citep{terminalbench}, only 89 are needed to try the agent on every task. One might reasonably ask, having got this far, whether it is worth making the remaining 356 runs. Much depends on what one proposes to do with the score. A change of a few points may be of little consequence in screening a large number of proposed modifications to an agent. It may quite reverse one's decision as to which of two modifications to retain. Even given an allowance, say four points either way, it is far from clear how to go about dispensing with runs. Should we omit some tasks altogether, try each of the 89 just once, or make all five attempts on some tasks and fewer on others?

Questions of this sort arise quite naturally in tuning the harness of a large language model (LLM) agent. In the case of SWE-bench~\citep{jimenez2023swebench}, the agent is given a GitHub issue to resolve. There may be a considerable amount of interaction with the environment in the course of arriving at a patch~\citep{yang2024sweagent,wang2025openhands}. All this work goes into obtaining a single binary observation, namely whether the agent resolved the issue. Much the same consideration applies to other benchmarks on which an agent has to carry out a task to completion~\citep{yao2024taubench,siegel2024corebench,terminalbench}. To put a figure on the expense, the OpenHands team quotes \$760 to \$935 and over a day of sequential machine time for one pass over SWE-bench Verified~\citep{openhandsindex}. In an automated search over harnesses, or where the agent itself proposes successive modifications, we would incur this expense for each candidate evaluated in full, including those subsequently discarded.

We shall take the full score as given, in the sense that it is the score specified by the benchmark, and try to estimate it to within a prescribed tolerance with as few executions as possible. For the time being suppose that, as in much of the work on efficient evaluation of LLMs~\citep{polo2024tinybenchmarks,kipnis2024metabench,hofmann2025fluid,li2025atlas}, there is a single response to each question.

There is a curious difficulty with applying a subset method here. We are usually asked to supply the very quantity we wish to find out, viz., the number of tasks to run~\citep{polo2024tinybenchmarks,kipnis2024metabench,duan2026ptairt}. A fraction such as a fifth of the benchmark would appear to put different benchmarks on a comparable footing. Yet at this fraction, even with our own choice of tasks, we got within four points for 95\% of agents on SWE-bench Lite and only 41\% on $\tau$-bench airline (Table~\ref{tab:operating}). Nor does a stopping criterion on the precision with which one has estimated an agent's ability, as in \atlas~\citep{li2025atlas}, tell us directly how far off we are in points.

The distinction is of some practical importance when the data on which we base our choice of tasks are scanty. \atlas, for instance, has the benefit of results on 3{,}467 to 4{,}680 LLMs~\citep{li2025atlas}. The corresponding numbers in our study range from 22 to 174 agents. By chance alone a task may discriminate very well amongst a few agents. The better it appears to discriminate, the more likely an adaptive procedure is to pick it.

Our procedure, \method, makes use of a simple circumstance. For each of the earlier agents we can work out, at any stage of an abbreviated evaluation, just how much error we would have made had we stopped there. We regularize the task parameters, replay the choice of successive tasks on these agents and use the errors so obtained to calibrate a stopping rule. For ranking several agents we can also use the replays to settle on a common number of tasks in advance.

We can now return to the 356 runs left over in our example. An agent may fail on a second attempt at a task it has just solved~\citep{mustahsan2025icc}. It is the average over the prescribed attempts that enters the score. Having tried every task once, we give preference to those for which a further observation would, in expectation, remove most of the uncertainty in the score. To our knowledge the allocation of repeat attempts has not previously been considered in sequential methods for efficient agent benchmarking.

We make the following contributions.
\begin{itemize}[leftmargin=*]
\item We give a procedure for choosing how many tasks to administer for a specified score tolerance and, where appropriate, which tasks to repeat.
\item We give a randomized alternative that uses the agent's own results to assess error when earlier agents are scarce or unrepresentative. A conformal alternative~\citep{angelopoulos2024crc} bounds the probability of exceeding the tolerance for agents from the same population.
\item We compare \method\ with six baselines on six benchmarks. At equal budgets the largest reduction in score error relative to the adaptive baselines \fluid~\citep{hofmann2025fluid} and \atlas\ was 30\%. At four points the observed coverage on random splits ranged from 91\% to 97\% (target 95\%), falling as low as 73\% for \atlas. With repeat attempts we saved about 20\% of the runs for much the same error as uniform rerunning.
\end{itemize}

\section{Background and Related Work}
\label{sec:preliminaries}
\label{sec:related}

\paragraph{Item response theory and adaptive testing.}
It is worth spelling out what is being estimated in a computerized adaptive test (CAT), since we shall use much of the machinery of such tests for a somewhat different purpose. In the terminology of item response theory (IRT) our tasks are items. Let $\theta_i$ denote the ability of the $i$th agent. In the two-parameter logistic (2PL) model~\citep{lord1980applications,embretson2000irt}, item $j$ has difficulty $b_j$ and discrimination $a_j>0$. At ability $\theta$ the probability of a correct response and the Fisher information about $\theta$ furnished by that response are, respectively,
\begin{equation}
    p_j(\theta)=\operatorname{sigmoid}\!\left(a_j(\theta-b_j)\right),
    \qquad I_j(\theta)=a_j^2\,p_j(\theta)\bigl(1-p_j(\theta)\bigr).
    \label{eq:main-2pl}
\end{equation}
One fits the item parameters once, using agents for which the entire record is available. In administering the test one takes these estimates as given, presents the unused item for which $I_j(\hat\theta_i)$ is greatest, revises $\hat\theta_i$ in the light of the response, and so on~\citep{wainer2000cat}. If $Q_i$ is the set of items administered, a usual prescription is to continue until $\bigl(\sum_{j\in Q_i}I_j(\hat\theta_i)\bigr)^{-1/2}$ is sufficiently small. Small in what units? The expression is a standard error for $\hat\theta_i$. Even if we could take the item parameters as known, we should still have to translate a specification in points on a particular benchmark into one on the ability scale (Appendix~\ref{app:background}).

\paragraph{Efficient benchmarking.}
For some purposes one would prefer to administer exactly the same short test to everybody. tinyBenchmarks and metabench~\citep{polo2024tinybenchmarks,kipnis2024metabench} seek a representative subset for this purpose. A particularly simple prescription is to keep items of intermediate difficulty as judged by past pass rates~\citep{ndzomga2026efficient}. Fixed items serve a somewhat different purpose in Growing Pains~\citep{habba2026growingpains}, where they anchor the calibration of new datasets across hundreds of models.

It is quite possible to let the identity of every item but the first depend on the responses and still to specify the length of the test beforehand. Thus in reading results on adaptive selection it matters how the authors arrived at the lengths reported. \fluid~\citep{hofmann2025fluid} varies the number of items from 10 to 500. The main comparison in \ptairt~\citep{duan2026ptairt} is at a tenth of the bank. Both \fluid\ and \atlas~\citep{li2025atlas} select items as the test proceeds and consider stopping on the standard error discussed above. For the choice of item one can even estimate difficulty from the wording of the task, as in \citet{truong2025amortized}.

Why bother with a response model at all if it is the pass rate we want? One can draw tasks at random and continue until an interval for the pass rate is sufficiently narrow~\citep{wang2025cereval,zhou2026celeus,hsu2026sequential,arviv2026stopguessing}. This has the considerable attraction of requiring no past responses. To get some idea of the cost, we replayed the tasks in uniform random order, allowing four points of error. On SWE-bench Verified a betting confidence sequence for sampling without replacement took 420 tasks out of 500. Even reading a fixed-sample interval repeatedly, with no allowance for the repeated looks, took 250. Our corresponding figure using past responses was 112. On CORE-bench Hard the three figures were much closer, 42, 41 and 30 out of 45. We use a regularized IRT fit to choose tasks and allocate repeat attempts, and calibrate the error of the score estimate itself.

\paragraph{Agent-specific information.}
There is other information one might use in addition to the responses. Agent Psychometrics~\citep{ge2026agentpsych} relates success to task features and to components of ability associated with the model and scaffold. In \ptairt~\citep{duan2026ptairt}, earlier trajectories enter both the choice of a training subset and the estimation of ability.

\section{Method}
\label{sec:procedure}
\label{sec:method}

Suppose for the moment that we have seen an agent solve 30 of the 50 tasks we have given it. On a test of 500 tasks we know the contribution of these successes to the final score exactly, namely $30/500$. The difficulty is what to put down for the other 450 tasks. In particular, if we chose the 50 with some care, we can hardly assume that the agent would solve the remaining tasks in the same proportion.

Write $N$ for the number of tasks. By a \emph{run} we mean one attempt at one task, with outcome $Y_{ij}\in\{0,1\}$ for agent $i$ on task $j$. With one run per task, as in our main protocol, the quantity we wish to estimate is
\begin{equation}
    s_i=\frac{1}{N}\sum_{j=1}^{N}Y_{ij}.
    \label{eq:single-score}
\end{equation}
Where the instructions call for $T_{ij}$ attempts, let $Y_{ijr}$ be the outcome on attempt $r$. We must average within a task before averaging over tasks, since otherwise tasks with more attempts would count for more. Thus we have
\begin{equation}
    s_i=\frac{1}{N}\sum_{j=1}^{N}\frac{1}{T_{ij}}\sum_{r=1}^{T_{ij}}Y_{ijr},
    \qquad Y_{ijr}\in\{0,1\}.
    \label{eq:truth-score}
\end{equation}
We deal first with $T_{ij}=1$, for which $Y_{ij}=Y_{ij1}$ and Equation~\ref{eq:single-score} applies. We return to $T_{ij}>1$ in Section~\ref{sec:repeat-irt}.

For a specified $\varepsilon$ we want $|\hat s_i-s_i|\le\varepsilon$ at as little expense in runs as possible. We shall distinguish the \emph{test agent}, for which we pay for each outcome we request, from the \emph{historical agents}, for which we already have complete records. The latter serve twice, once to estimate the difficulty $b_j$ and discrimination $a_j$ in Equation~\ref{eq:main-2pl}, and again to assess the errors we are likely to make if we stop early.

\subsection{Overview}
\label{sec:overview}

\begin{figure}[t]
\centering
\includegraphics[width=\textwidth]{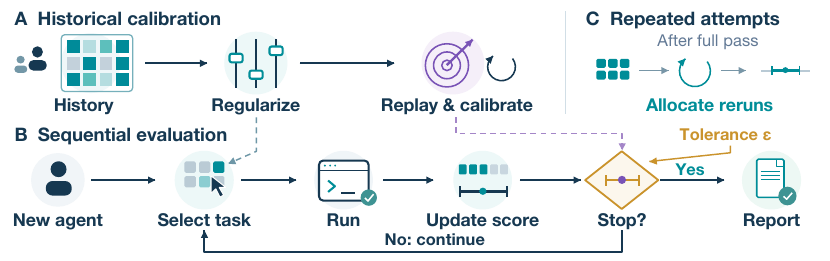}
\caption{\textbf{\method\ overview.} \textbf{(A)} Training fits the task parameters and calibrates the stopping rule on historical agents. \textbf{(B, C)} Evaluation selects and runs tasks until the calibrated error is within $\varepsilon$, and reruns tasks when a benchmark requires repeated attempts.}
\label{fig:protocol}
\end{figure}

Figure~\ref{fig:protocol} shows what happens between two successive runs. Having revised our estimate of the score in the light of the last answer, we need an estimate of its error in points. We adjust the model's prediction of this error by what we have learnt from the historical agents. Unless the adjusted figure is small enough or we have exhausted the allowance of tasks, we pick another task. Two agents need not get as far as one another in the test.

We use the same fitted task parameters for two rather different decisions, where to spend another attempt (Section~\ref{sec:repeat-irt}) and how many tasks to allow each member of a group we wish to rank (Section~\ref{sec:certificate}). Each has its own criterion.

\subsection{Regularized task parameters}
\label{sec:adaptive}

Observe the square on $a_j$ in Equation~\ref{eq:main-2pl}. With few agents it is quite possible for a task to separate them well by accident. An unduly large estimate of $a_j$ then makes this very task attractive to a procedure looking for information~\citep{vanderlinden2000capitalization}. In fitting the 2PL we therefore confine $a_j$ to $[0.4,2.5]$ and charge a penalty $\lambda\sum_j(a_j-1)^2$ for departures from unity. How far to pull the estimates back towards one we decide by varying $\lambda$ on a validation set drawn from the historical agents.

\subsection{Task selection and score estimation}
\label{sec:sequential}

Starting with a normal prior fitted on the historical agents, we revise the distribution of $\theta_i$ after each response. At its current mean $\hat\theta_i$ we look for the unused task with the greatest $I_j(\hat\theta_i)$. If we have so far administered the tasks in $Q_i$, our estimate is
\begin{equation}
    \hat s_i=\frac{1}{N}\Bigl(\sum_{j\in Q_i}Y_{ij1}+\sum_{j\notin Q_i}p_j(\hat\theta_i)\Bigr).
    \label{eq:main-score}
\end{equation}
In our example, suppose the second sum comes to 250. We would report $(30+250)/500=56\%$, whereas extrapolating the observed proportion $30/50$ would give 60\%. Notice that however poor the fit, the model gets no say in the first sum. Algorithm~\ref{alg:protocol-a} in Appendix~\ref{app:background} gives the procedure in full.

\subsection{Calibrated stopping rule}
\label{sec:stopping}

For the purpose of deciding whether to go on, merely putting the posterior mean into Equation~\ref{eq:main-score} will not do. There is uncertainty both about the mean number of further successes and about the outcomes at a given mean. Integrating over ability to allow for both, we obtain the following prediction of absolute error after $K$ tasks,
$u_i(K)=\sqrt{2/\pi}\,\operatorname{SD}_{\mathrm{post}}(\hat s_i)$.
Here $\operatorname{SD}_{\mathrm{post}}$ is the posterior standard deviation of the score, and $\sqrt{2/\pi}$ converts it into the mean absolute error of a normal variable. It assumes known task parameters and can understate the error.

We can check the prediction before using it. On each internal division of the historical agents we fit on one part and administer the test to the other, revealing one response at a time. Since we know how each of these agents actually scored, we can enter alongside each $u$ the error $e=|\hat s_i-s_i|$ we would have made at that point. Sort these pairs on $u$ and group them into ten bins. For target coverage $1-\alpha$, take the $(1-\alpha)$-quantile of the ratios $e/u$ in the appropriate bin as our factor $c_{1-\alpha}(u)$. We stop at the first $K$ for which
\begin{equation}
    c_{1-\alpha}\bigl(u_i(K)\bigr)\,u_i(K)\le\varepsilon.
    \label{eq:stop}
\end{equation}
For example, at four points ($\varepsilon=0.04$ on our $[0,1]$ scale), an error prediction of one point will do even if we have to treble it. There is a proviso. We go no further than $K_{\max}=\min(N,200)$ and count the agent at $K_{\max}$ even if Equation~\ref{eq:stop} still fails there. At the stopping times selected in replay we also keep the errors with their signs. We subtract their mean from the score we report.

By coverage we mean the proportion of agents for which $|\hat s_i-s_i|\le\varepsilon$. We put $\alpha=0.05$ in this \emph{default rule}. How near we come to 95\% is an empirical matter, depending in particular on how well the earlier agents represent the new ones. No assurance about an individual agent follows.

There are two respects in which one might find this arrangement unsatisfactory.

One may have little reason to trust the earlier records. In the \emph{randomized variant} we can check our predictions against the agent actually under test. We draw from the unused tasks, favouring those about which we are least certain but giving each a positive chance. We correct the score with the errors we observe, weighting by the reciprocal of the probability of selection. Both the variability of the corrected estimates and the model estimate of variance enter the stopping criterion.

Alternatively, even with representative agents one may require a bound on risk. In the \emph{conformal variant} we substitute a single $c$, chosen by conformal risk control~\citep{angelopoulos2024crc}, for the ten factors. For a new draw from the same population the probability of missing by more than $\varepsilon$ is then at most $\alpha$. We pay for this assurance in extra tasks (Appendix~\ref{sec:crc}).

\subsection{Extension to repeated attempts}
\label{sec:repeat-irt}

Suppose now that we have gone once through the list of tasks. We call this a \emph{pass}. For Equation~\ref{eq:truth-score} we may still have most of the runs ahead of us. In our usual arrangement we make this first pass as a matter of course and decide how to distribute the remaining attempts.

A fresh start on a task need not imply that we know nothing about the outcome. An otherwise able agent may, for instance, be unable to use a particular tool. Each time we reset the agent and its environment we leave this disability intact. We take the attempts to be independent given the unknown chance $p_{ij}$ of success, allowing for departures from the 2PL prediction by an \emph{agent--task effect} $\delta_{ij}$,
\begin{equation}
    \operatorname{logit}p_{ij}=a_j(\theta_i-b_j)+\delta_{ij},
    \quad \delta_{ij}\sim\mathcal N(0,\sigma_j^2),
    \quad Y_{ijr}\mid p_{ij}\sim\operatorname{Bernoulli}(p_{ij}).
    \label{eq:repeat-irt}
\end{equation}
We estimate $\sigma_j$ from earlier attempts. There is just one $\delta_{ij}$ for all attempts by $i$ at $j$. Thus after a failure we revise downwards our estimate of $p_{ij}$ for the next attempt, even though nothing in the conduct of that attempt has changed.

With $\bar p=\E[p_{ij}]$ and $\rho=\Var(p_{ij})/[\bar p(1-\bar p)]$, the variance of the average of $R$ attempts is
\begin{equation}
    \Var(\bar Y_{ij})=\frac{\bar p(1-\bar p)}{R}\{1+(R-1)\rho\}.
    \label{eq:design-effect}
\end{equation}
Letting $R$ increase indefinitely would still leave us with $\Var(p_{ij})$ in this prediction. How much we stand to gain by trying again consequently depends on the uncertainty about the pair.

\label{sec:rerun}
\paragraph{Allocating reruns.} After one run on every task, we estimate the score from observed successes and posterior predictions for all remaining attempts. Let $V_{ij}$ be the variance of an agent--task pair's contribution to that score and $V_{ij}^{(y)}$ its variance after observing one further outcome $y$. The expected reduction is
\begin{equation}
    g_{ij}=V_{ij}-\bigl[\hat p_{ij}V_{ij}^{(1)}+(1-\hat p_{ij})V_{ij}^{(0)}\bigr].
    \label{eq:voi}
\end{equation}
Here $\hat p_{ij}$ is the predicted probability that the next attempt succeeds. The criterion $g_{ij}$ is computed for each pair separately, under the joint posterior of the ability and the pair effect. It ignores the covariance that the shared ability creates between pairs, so it approximates the reduction in the variance of the whole score. We allocate batches of reruns to tasks with the largest $g_{ij}$. Tables~\ref{tab:main-reruns} and~\ref{tab:joint-budget} fix the run budget in advance. A tolerance-based rerun rule is evaluated in Appendix~\ref{sec:results-rerun-alloc}. Every method's budget includes the first pass. \rev{The criterion does not depend on the first pass, because Equation~\ref{eq:voi} is also defined for a pair that has not been run. When a first pass is not required, we apply it to all agent--task pairs, and one budget covers both.}

\subsection{Extension to ranking a group of agents}
\label{sec:certificate}

If several versions of an agent are up for selection, or a batch of submissions is to be placed on a leaderboard, it may suffice to get their order right. We then settle on a common number $K^*$ of tasks before seeing a single response from the group. To see how large to make it, compare the variance $V$ of historical abilities with the variance $v(K)$ of an ability estimate based on $K$ tasks. For the latter we replay the test on the historical agents and average the reciprocals of the accumulated Fisher information. A Gaussian approximation gives the following prediction $\widehat\tau(K)$ of Kendall's $\tau$ with the true order and hence our \emph{group-budget rule},
\begin{equation}
    \widehat\tau(K)=\frac{2}{\pi}\arcsin\sqrt{\frac{V}{V+v(K)}}+d,
    \qquad K^*=\min\{K\ge4:\widehat\tau(K)-m_q(K)\ge\tau^*\},
    \label{eq:main-certificate}
\end{equation}
where we ask for correlation $\tau^*$ and allow at least four tasks. We correct the approximation by the offset $d$ measured on replay at the full length of the test. To allow for overprediction we subtract $m_q(K)$, the $q$-quantile of the excess of predicted over observed correlation on internal historical splits. Only the number $K^*$ is common to the group. We choose the tasks adaptively for each agent and order the agents by posterior mean ability (Appendix~\ref{app:operating-points}).

\section{Experimental Setup}
\label{sec:setup}
\label{sec:experiments}

One can leave out a row or a column of a table of agents by tasks. It is important here that we left out rows. We wished to find out how well we could score an agent we had never seen on tasks about which we already knew something. On Toolathlon, for example, this left us with 16 complete records from which to learn and six agents to score. We made 30 random divisions on each benchmark in the proportions 75\% and 25\%, using each division for all the methods.

Table~\ref{tab:benchmarks} gives particulars of the data, taken from the public leaderboards and the collections of responses available to us~\citep{kapoor2025hal,ge2026agentpsych}. We have two sets of repair problems (SWE-bench Verified and Lite), one of scientific reproduction problems (CORE-bench Hard), two involving the use of tools ($\tau$-bench airline and Toolathlon), and one of terminal tasks (Terminal-Bench 2.0)~\citep{jimenez2023swebench,siegel2024corebench,yao2024taubench,li2025toolathlon,terminalbench}.
\begin{table}[t]
\centering\footnotesize
\setlength{\tabcolsep}{5pt}
\begin{tabular}{llrrrr}
\toprule
Benchmark & Domain & Agents & Tasks & Attempts per task & Runs per evaluation \\
\midrule
SWE-bench Verified & code repair & 174 & 500 & 1 & 500 \\
SWE-bench Lite & code repair & 84 & 300 & 1 & 300 \\
CORE-bench Hard & scientific reproduction & 66 & 45 & 1 & 45 \\
$\tau$-bench airline & tool use & 47 & 50 & 1 & 50 \\
Terminal-Bench 2.0 & terminal tasks & 127 & 89 & 5 & 445 \\
Toolathlon & tool use & 22 & 108 & 3 & 324 \\
\bottomrule
\end{tabular}
\caption{\textbf{Evaluation datasets.} Runs per evaluation is what the official protocol spends on one agent.}
\label{tab:benchmarks}
\end{table}

For a given division we could ask how far out we were on average, how often we were out by more than the allowance, or how nearly we got the agents in the right order. For the first we took absolute differences in percentage points from the full pass rates and averaged them (MAE). For the second we allowed four, three and two points in turn, aiming to be within the allowance 95\% of the time. For the third we computed Kendall's $\tau$ on the held-out rows, taking the order by full score as given.

We used the authors' implementations of tinyBenchmarks, \fluid, \atlas\ and \ptairt~\citep{polo2024tinybenchmarks,hofmann2025fluid,li2025atlas,duan2026ptairt}. Two further comparisons use the same subset for every test agent in a split. In one we followed classical test theory (CTT), retaining the tasks most highly correlated with the earlier agents' full scores. In the other we retained tasks with intermediate pass rates~\citep{ndzomga2026efficient}. Appendix~\ref{sec:baselines} details how we obtained a prediction of the full pass rate from each baseline.

There is a small trap in comparing costs. Selecting one Terminal-Bench 2.0 task in Table~\ref{tab:stop} entitles a method to see the outcome of a vote. Selecting it in Table~\ref{tab:main-reruns} entitles it to see just one attempt. The distinction applies equally to Toolathlon. In either case we judge the answer against Equation~\ref{eq:truth-score}.
\begin{itemize}[leftmargin=*,nosep]
\item When choosing \emph{tasks} (Tables~\ref{tab:stop}, \ref{tab:operating}, \ref{tab:main20} and~\ref{tab:ttt}), choosing one task incurs the cost of all its recorded attempts. We took the majority vote on that task for every method including our own, with one exception. The random subset in Table~\ref{tab:operating} gets the average of all its attempts.
\item When choosing \emph{runs} (Table~\ref{tab:main-reruns}), we allowed each method one attempt on every task before allocating the remaining runs. We used precisely the same score estimator for \method\ and for uniform rerunning, so that any difference between the two is due to where the runs went. A third method makes the allocation as in \method\ but fits a binomial 2PL omitting $\delta_{ij}$ in Equation~\ref{eq:repeat-irt}. In Table~\ref{tab:joint-budget} we removed the requirement of a first pass and charged all attempts to a single budget (Section~\ref{sec:main-reruns}).
\end{itemize}

For the bootstrap we kept the results on any one division together in drawing a resample (2,000 resamples in the main comparisons). The intervals are unadjusted except for the fixed-budget comparisons of score error with \atlas\ and random subsets, where we used Holm's correction (Appendix~\ref{sec:baselines}). For details of the construction of the data and the implementations see Appendix~\ref{app:experiment-details}, and for the choice of penalty see Appendix~\ref{sec:lamrule}.

\section{Results}
\label{sec:results}

\subsection{Estimating one agent's score}
\label{sec:main-stop}

Had we known beforehand how many tasks we were going to use on average, we could have given every agent just that number and done about as well. This is the comparison between \emph{met} and \emph{fixed} in Table~\ref{tab:stop}. There is a small difference in scoring here, since only the former includes the correction for stopping bias. The point of the rule is that we did not have to supply this number. We supplied an allowance of four, three or two percentage points.

Take four points. We got within this allowance for 91--97\% of the agents, using about a fifth of Verified and of Lite, 45\% of Toolathlon and fully 67--82\% of the three smaller tests. On CORE-bench Hard a single answer is worth 2.22 points, on $\tau$-bench airline two points. We can thus afford a discrepancy of less than two answers on the former and just two on the latter, as against twenty on Verified.

\begin{table}[t]
\centering\footnotesize
\setlength{\tabcolsep}{6pt}
\begin{tabular}{lrccrccrcc}
\toprule
& \multicolumn{3}{c}{$\varepsilon = 4$ points} & \multicolumn{3}{c}{$\varepsilon = 3$ points} & \multicolumn{3}{c}{$\varepsilon = 2$ points} \\
\cmidrule(lr){2-4}\cmidrule(lr){5-7}\cmidrule(lr){8-10}
Benchmark (tasks) & tasks & met & fixed & tasks & met & fixed & tasks & met & fixed \\
\midrule
Verified (500) & 112 & 0.94 & 0.92 & 170 & 0.93 & 0.90 & 191 & 0.81 & 0.79 \\
Lite (300) & 63 & 0.94 & 0.95 & 105 & 0.94 & 0.93 & 148 & 0.94 & 0.93 \\
CORE (45) & 30 & 0.95 & 0.93 & 33 & 0.95 & 0.93 & 38 & 0.97 & 0.94 \\
$\tau$-bench (50) & 41 & 0.97 & 0.96 & 44 & 0.97 & 0.96 & 45 & 0.98 & 0.96 \\
TB 2.0 (89) & 64 & 0.91 & 0.91 & 83 & 0.83 & 0.83 & \emph{all} & 0.62 & 0.61 \\
Toolathlon (108) & 49 & 0.94 & 0.92 & 67 & 0.92 & 0.88 & 98 & 0.78 & 0.79 \\
\bottomrule
\end{tabular}
\caption{\textbf{The stopping rule at three tolerances $\varepsilon$.} \emph{Tasks} is the mean number of tasks at stopping, and \emph{met} is the share of test agents whose error is within $\varepsilon$ (target 0.95). \emph{Fixed} is the share within $\varepsilon$ if every agent instead ran this mean number of tasks, and \emph{all} means that the whole benchmark is run. On Terminal-Bench 2.0 at two points, every agent runs all tasks. The estimate is then the majority-label pass rate, while the reference averages attempts, so only about 0.6 of agents fall within two points. An agent that reaches $K_{\max}=\min(N,200)$ without meeting Equation~\ref{eq:stop} is counted at $K_{\max}$. On Verified this happens to 2\%, 54\% and 85\% of test agents at four, three and two points, and on Lite to 5\% at two points. \emph{Met} subtracts a stopping-bias correction estimated on historical agents, and \emph{fixed} does not.}
\label{tab:stop}
\end{table}

\begin{table}[t]
\centering\footnotesize
\setlength{\tabcolsep}{4pt}
\begin{tabular}{lcccccccc}
\toprule
& \multicolumn{3}{c}{A fifth of the tasks} & \multicolumn{2}{c}{\atlas's rule} & \multicolumn{3}{c}{\method's rule} \\
\cmidrule(lr){2-4}\cmidrule(lr){5-6}\cmidrule(lr){7-9}
Benchmark (tasks) & tasks & random & \method & tasks & met & tasks & random & met \\
\midrule
Verified (500) & 100 & 0.67 & 0.91 & 48 & 0.73 & 112 & 0.71 & \textbf{0.94} \\
Lite (300) & 60 & 0.53 & \textbf{0.95} & 104 & 0.82 & 63 & 0.55 & 0.94 \\
CORE (45) & 9 & 0.26 & 0.54 & 40 & \textbf{0.96} & 30 & 0.63 & 0.95 \\
$\tau$-bench (50) & 10 & 0.27 & 0.41 & 46 & 0.93 & 41 & 0.81 & \textbf{0.97} \\
TB 2.0 (89) & 18 & 0.42 & 0.70 & 74 & 0.90 & 64 & \textbf{0.91} & \textbf{0.91} \\
Toolathlon (108) & 22 & 0.53 & 0.75 & 55 & 0.80 & 49 & 0.79 & \textbf{0.94} \\
\bottomrule
\end{tabular}
\caption{\textbf{Three ways to set the number of tasks at a four-point tolerance: a fixed fifth of the tasks, \atlas's stopping rule, and \method's stopping rule.} Entries other than task counts are the share of test agents within four points of their full-benchmark score, and bold marks the highest share in each row. \emph{Random} is a uniform random subset of the same size, scored by the pass rate of all attempts it ran.}
\label{tab:operating}
\end{table}

How much of this result could we have obtained merely by drawing more tasks at random? In Table~\ref{tab:operating}, a random fifth of the tasks sufficed for 26--67\% of agents. Choosing the fifth ourselves raised the range to 41--95\%. Even allowing the random draw as many tasks as our stopping rule used gave 55--91\%, against our 91--97\%. The one tie, at 91\% on Terminal-Bench 2.0, deserves mention. The random draw had the benefit of the average of all attempts on the tasks it drew, whereas we worked with the majority vote.

For \atlas\ we took the most stringent standard error in its paper, stopping below 0.1. On Verified we spent more tasks than \atlas\ and got more agents within tolerance. Elsewhere we spent fewer for much the same or better coverage.

If we are to spend a fifth of the tasks in any event, the largest advantage over the adaptive methods occurs on Lite (Table~\ref{tab:main20}). The errors in points were 1.56 for \method, 2.23 for \atlas\ and 2.05 for \fluid, reductions of 30\% and 24\%, respectively. Our mean error at this budget was lower than that of each of the six baselines on all six tests.
\begin{table}[t]
\centering\footnotesize
\setlength{\tabcolsep}{2pt}
\begin{tabular}{lcccccccccccc}
\toprule
& \multicolumn{2}{c}{Verified (100)} & \multicolumn{2}{c}{Lite (60)} & \multicolumn{2}{c}{CORE (9)} & \multicolumn{2}{c}{$\tau$-bench (10)} & \multicolumn{2}{c}{TB 2.0 (18)} & \multicolumn{2}{c}{Toolathlon (22)} \\
\cmidrule(lr){2-3}\cmidrule(lr){4-5}\cmidrule(lr){6-7}\cmidrule(lr){8-9}\cmidrule(lr){10-11}\cmidrule(lr){12-13}
Method & MAE & $\tau$ & MAE & $\tau$ & MAE & $\tau$ & MAE & $\tau$ & MAE & $\tau$ & MAE & $\tau$ \\
\midrule
tinyBenchmarks & 3.13$^{\dagger}$ & 0.908$^{\dagger}$ & 3.09$^{\dagger}$ & 0.857$^{\dagger}$ & 8.89$^{\dagger}$ & 0.622$^{\dagger}$ & 9.55$^{\dagger}$ & 0.525$^{\dagger}$ & 5.33$^{\dagger}$ & 0.834$^{\dagger}$ & 6.83$^{\dagger}$ & 0.660$^{\dagger}$ \\
CTT subset & 2.70$^{\dagger}$ & 0.915$^{\dagger}$ & 3.10$^{\dagger}$ & 0.868$^{\dagger}$ & 5.78$^{\dagger}$ & 0.692$^{\dagger}$ & 6.29 & 0.595 & 4.58$^{\dagger}$ & 0.845$^{\dagger}$ & 3.91$^{\dagger}$ & 0.747$^{\dagger}$ \\
Mid-range subset & 4.08$^{\dagger}$ & 0.914$^{\dagger}$ & 2.62$^{\dagger}$ & 0.898$^{\dagger}$ & 6.36$^{\dagger}$ & 0.726$^{\dagger}$ & 6.46 & \textbf{0.653} & 5.50$^{\dagger}$ & 0.816$^{\dagger}$ & 3.33$^{\dagger}$ & 0.802 \\
\ptairt & 2.47$^{\dagger}$ & 0.905$^{\dagger}$ & 3.09$^{\dagger}$ & 0.849$^{\dagger}$ & 8.51$^{\dagger}$ & 0.665$^{\dagger}$ & 7.26$^{\dagger}$ & 0.590 & 4.55$^{\dagger}$ & 0.868$^{\dagger}$ & 6.80$^{\dagger}$ & 0.745$^{\dagger}$ \\
\fluid & 1.89$^{\dagger}$ & 0.918$^{\dagger}$ & 2.05$^{\dagger}$ & 0.887$^{\dagger}$ & 5.88$^{\dagger}$ & 0.751 & 7.00$^{\dagger}$ & 0.538$^{\dagger}$ & 3.05 & 0.896$^{\dagger}$ & 3.50$^{\dagger}$ & 0.719$^{\dagger}$ \\
\atlas & 2.00$^{\dagger}$ & 0.920$^{\dagger}$ & 2.23$^{\dagger}$ & 0.885$^{\dagger}$ & 5.43 & 0.757 & 7.91$^{\dagger}$ & 0.547$^{\dagger}$ & 3.04 & 0.902 & 4.01$^{\dagger}$ & 0.723$^{\dagger}$ \\
\textbf{\method} & \textbf{1.77} & \textbf{0.925} & \textbf{1.56} & \textbf{0.923} & \textbf{5.09} & \textbf{0.763} & \textbf{6.13} & 0.637 & \textbf{3.01} & \textbf{0.908} & \textbf{2.89} & \textbf{0.839} \\
\bottomrule
\end{tabular}
\caption{\textbf{Score error and ranking quality at a fifth of the benchmark, with task counts in parentheses.} MAE is in percentage points and $\tau$ is the Kendall correlation among test agents, averaged over 30 splits. Bold marks the best value in each column, and $^{\dagger}$/$^{\ast}$ mark values significantly worse/better than \method. Marks on \atlas's score error on the four single-attempt benchmarks are Holm-adjusted (Appendix~\ref{sec:baselines}), and all other marks are unadjusted 95\% paired bootstrap intervals. \atlas's fit failed on 2 of the 30 $\tau$-bench splits. Its $\tau$-bench entries average the other 28, and its paired tests use those 28.}
\label{tab:main20}
\end{table}

\subsection{Deciding which tasks to run again}
\label{sec:main-reruns}

One way of reading Table~\ref{tab:main-reruns} is to ask how many of the 267 runs spent on three passes of Terminal-Bench 2.0 we could have spared. At 214 runs we were already down to 0.81 points of error, compared with 0.87 for the three uniform passes. The saving is about 20\%. On Toolathlon the corresponding comparison is 216 runs against 270, with errors of 0.55 and 0.56 points. At each budget tabulated we also obtained the least error when comparing like numbers of runs. For the 14 models for which we have public cost records on Toolathlon, we estimate a saving of 25.4\% in dollars (Appendix~\ref{sec:toolathlon}).
\begin{table}[t]
\centering\footnotesize\setlength{\tabcolsep}{5pt}
\begin{tabular}{lcccccccc}
\toprule
& \multicolumn{4}{c}{TB 2.0 (89 tasks, 445 runs in full)} & \multicolumn{4}{c}{Toolathlon (108 tasks, 324 runs in full)} \\
\cmidrule(lr){2-5}\cmidrule(lr){6-9}
Total runs per agent & 134 & 214 & 267 & 356 & 162 & 216 & 259 & 270 \\
\midrule
Uniform rerunning & 1.62 & 1.12 & 0.87 & 0.55 & 1.35 & 0.88 & 0.64 & 0.56 \\
Binomial 2PL & 1.64 & 0.95 & 0.67 & 0.24 & 1.09 & 0.64 & 0.23 & 0.15 \\
\textbf{\method} & \textbf{1.36} & \textbf{0.81} & \textbf{0.54} & \textbf{0.20} & \textbf{0.93} & \textbf{0.55} & \textbf{0.22} & \textbf{0.13} \\
\bottomrule
\end{tabular}
\caption{\textbf{Score error after rerunning selected tasks.} Every method runs each task once and then reruns tasks, and each column is the total number of runs per agent. Entries are MAE in percentage points, averaged over 30 splits. Uniform rerunning and \method\ use the same score estimator. The binomial-2PL row allocates and estimates with its own model, which treats attempts as independent, so its error differs already after the first pass.}
\label{tab:main-reruns}
\end{table}

We have so far insisted on seeing every task once. In Table~\ref{tab:joint-budget} we let a second attempt at one task compete with a first attempt at another for the same run (Section~\ref{sec:rerun}). All three rows aim at the average over all attempts. \emph{Uniform passes} takes tasks in random order on successive passes and averages what it sees. Both versions of \method\ use Equation~\ref{eq:voi} and predict the outcomes left unseen. To obtain the row \emph{without reruns} we simply struck each task off the list upon first using it.

Up to about half a pass it made little difference whether we struck the task off or left it on. Thereafter it paid to leave it on (Appendix~\ref{sec:joint-budget}). With reruns allowed we did better than uniform passes at every budget on both tests. On Terminal-Bench 2.0, for instance, 67 runs gave an error of 1.87 points, against 2.18 for a complete pass of 89.
\begin{table}[t]
\centering\footnotesize
\setlength{\tabcolsep}{2.3pt}
\begin{tabular}{l cccccccc cccccc}
\toprule
& \multicolumn{8}{c}{Terminal-Bench 2.0 (89 tasks)} & \multicolumn{6}{c}{Toolathlon (108 tasks)} \\
\cmidrule(lr){2-9}\cmidrule(lr){10-15}
Total runs per agent & 22 & 44 & 67 & 89 & 134 & 178 & 267 & 356 & 27 & 54 & 81 & 108 & 162 & 216 \\
\midrule
Uniform passes & 7.07 & 4.69 & 3.13 & 2.18 & 1.81 & 1.28 & 0.86 & 0.53 & 6.19 & 3.26 & 2.26 & 1.78 & 1.39 & 0.80 \\
\method\ without reruns & \textbf{3.46} & 2.48 & 2.17 & 2.15 & -- & -- & -- & -- & \textbf{3.52} & \textbf{2.16} & 1.77 & 1.77 & -- & -- \\
\method\ with reruns & 3.47 & \textbf{2.42} & \textbf{1.87} & \textbf{1.59} & \textbf{1.20} & \textbf{0.94} & \textbf{0.53} & \textbf{0.20} & 3.56 & 2.38 & \textbf{1.56} & \textbf{1.30} & \textbf{0.86} & \textbf{0.42} \\
\bottomrule
\end{tabular}
\caption{\textbf{One run budget for choosing tasks and reruns.} Each column is a total number of runs per agent, and entries are MAE in percentage points over 30 splits. Bold marks the lowest error in each column, and a dash marks a budget that needs reruns.}
\label{tab:joint-budget}
\end{table}

\subsection{Ranking a group of agents}
\label{sec:main-ranking}
\begin{table}[t]
\centering\footnotesize
\setlength{\tabcolsep}{3pt}
\begin{tabular}{llccc}
\toprule
Benchmark & Target & \fluid & \atlas & \method \\
\midrule
SWE-bench Verified & $\tau \geq 0.9$ & 57 $\pm$ 14 & 63 $\pm$ 14$^\dagger$ & \textbf{45 $\pm$ 13} \\
 & $\tau \geq 0.95$ & 208 $\pm$ 24$^\dagger$ & 198 $\pm$ 20$^\dagger$ & \textbf{188 $\pm$ 22} \\
\midrule
SWE-bench Lite & $\tau \geq 0.9$ & 79 $\pm$ 17$^\dagger$ & 76 $\pm$ 15$^\dagger$ & \textbf{48 $\pm$ 6} \\
 & $\tau \geq 0.95$ & 156 $\pm$ 23$^\dagger$ & 162 $\pm$ 22$^\dagger$ & \textbf{107 $\pm$ 26} \\
\midrule
CORE-bench Hard & $\tau \geq 0.9$ & 25 $\pm$ 3 & 26 $\pm$ 3 & \textbf{23 $\pm$ 1} \\
 & $\tau \geq 0.95$ & 34 $\pm$ 1$^\dagger$ & 35 $\pm$ 2$^\dagger$ & \textbf{32 $\pm$ 1} \\
\midrule
$\tau$-bench airline & $\tau \geq 0.9$ & 44 $\pm$ 2$^\dagger$ & 40 $\pm$ 2$^\dagger$ & \textbf{34 $\pm$ 3} \\
 & $\tau \geq 0.95$ & 47 $\pm$ 1$^\dagger$ & 45 $\pm$ 1$^\dagger$ & \textbf{43 $\pm$ 1} \\
\midrule
Terminal-Bench 2.0 & $\tau \geq 0.9$ & 19 $\pm$ 3$^\dagger$ & 17 $\pm$ 3 & \textbf{16 $\pm$ 2} \\
 & $\tau \geq 0.95$ & \textbf{51 [46, n.r.]} & n.r. & 67 [48, n.r.] \\
\bottomrule
\end{tabular}
\caption{\textbf{Tasks per test agent to reach a target Kendall $\tau$ with the order by full-benchmark score.} Here $\pm$ or brackets give the 95\% interval over splits. Bold marks the fewest tasks, n.r.\ means not reached on the whole benchmark, and $^\dagger$ means that \method\ needs significantly fewer tasks. \atlas's $\tau$-bench curve averages the 28 splits on which its fit succeeded.}
\label{tab:ttt}
\end{table}

We can answer the question of how many tasks to give a group either before or after observing the results. Table~\ref{tab:ttt} does the latter. At each task count we ordered the agents by each method's predicted full pass rate and compared this order with that by actual score. Reading along to the first count for which the average Kendall $\tau$ over 30 splits attained the specified value, we found \method\ required the fewest tasks in 9 of 10 cases.

For a decision in advance we had to rely on the historical agents alone (Section~\ref{sec:certificate}). Taking the 0.98 quantile for the margin $m_q$ ($q=0.98$), we met the target on average in 93\% of the splits (Appendix~\ref{sec:results-calibration}).

\subsection{Evaluating agents that differ from the historical ones}
\label{sec:shift-results}

A random division can put quite recent submissions on both sides of the divide. In practice, of course, we cannot use tomorrow's submissions to calibrate today's test. We therefore compared the default rule with the randomized one of Section~\ref{sec:stopping}, which can estimate error from the responses of the agent at hand even if there are few earlier agents to go on.
We made six cuts by date, using the earliest 50--75\% for training and the next 25\% for testing. Separately we reserved the best quarter by full score and drew 90\% of the remainder for training on each of 30 repetitions.

\begin{table}[t]
\centering\footnotesize
\setlength{\tabcolsep}{5pt}
\begin{tabular}{llrrrr}
\toprule
& & \multicolumn{2}{c}{Default rule} & \multicolumn{2}{c}{Randomized variant} \\
\cmidrule(lr){3-4}\cmidrule(lr){5-6}
Benchmark (tasks) & Test agents & Coverage & Tasks & Coverage & Tasks \\
\midrule
Verified (500) & Later submissions & 85\% & 61 & 95.0\% & 129 \\
Verified (500) & Strongest quarter & 95\% & 61 & 96.5\% & 108 \\
Lite (300) & Later submissions & 88\% & 60 & 96.0\% & 122 \\
Lite (300) & Strongest quarter & 82\% & 60 & 95.1\% & 129 \\
CORE (45) & Strongest quarter & 98\% & 43 & 90.6\% & 42 \\
$\tau$-bench (50) & Strongest quarter & 99\% & 44 & 100.0\% & 50 \\
\bottomrule
\end{tabular}
\caption{\textbf{The default rule and the randomized variant when test agents differ from the historical agents.} Coverage is the share of test agents within four percentage points of the full score, with a target of 95\%. Tasks is the mean number of tasks run.}
\label{tab:main-randomized-shift}
\end{table}

On the later Verified submissions the default rule used 61 tasks on average. It got within four points for only 85\% of agents (Table~\ref{tab:main-randomized-shift}). We could get back to the intended 95\% by randomizing, at the cost of running 129 tasks. On Lite we obtained 88\% with the default rule on later submissions and only 82\% on the best quarter.

On both SWE-bench tests randomization gave close to 95\% in either arrangement, using more tasks but still well short of a full pass. We would have gained little by making the same change on the two small tests. The default already met the target, whereas with randomization we achieved 90.6\% on CORE and used all 50 tasks on $\tau$-bench. There are, after all, only about two tasks in our entire allowance here (Section~\ref{sec:main-stop}). On Terminal-Bench 2.0 we drew individual attempts. With 148--157 of the 445 runs we came a little short at 92.5--93.4\%.

Finally we withheld even the earlier responses on Verified and Lite (Appendix~\ref{sec:active}). With nothing to go on but the new agent's record, the randomized procedure used 250 tasks out of 500 on Verified and 184 out of 300 on Lite, for 95\% and 96\% coverage respectively.

\section{Analysis}
\label{sec:components}

On $\tau$-bench with ten tasks our correlation with the final order was 0.617 (last column of Table~\ref{tab:attrib}). How much of this figure would we have lost by borrowing the estimate of ability from \fluid? Very little, as it turns out, just 0.006. Had we borrowed the task parameters instead we should have lost 0.101. We have deliberately picked the column in which both differences were greatest. In one instance, Terminal-Bench 2.0 with nine tasks, we should even have gained 0.003 by the latter substitution. Subject to this qualification we attribute most of the improvement to regularizing the task parameters.

It is tempting to read Appendix~\ref{sec:results-compress} as saying that we could get by with 15 to 20 earlier agents. This would be a fair reading for predicting scores on Verified, Lite and Terminal-Bench, where we lost little in accuracy by so restricting the fit. But we told the procedure in advance to run a tenth of the tasks. How many agents we should need if we also left it to decide when to stop remains open.

\section{Limitations}
\label{sec:limitations}

There is a difficulty with relying on early submissions to tell us how accurately we shall score later ones. The sort of agent for which we most want a new evaluation may be poorly represented amongst those we have already evaluated. We fell short of the nominal coverage in just this circumstance (Section~\ref{sec:shift-results}). Randomization helped on SWE-bench, though it carries no coverage guarantee. We have no general answer as to how many agents one needs for calibration.

There is also rather little room for economy on a benchmark of fewer than 100 tasks, each of which accounts for more than a point (Appendix~\ref{app:oracle-bound}). Our estimate of a saving of about 20\% from allocating repeat attempts comes from just two benchmarks, Terminal-Bench 2.0 and Toolathlon. On Terminal-Bench 2.1 and 4.0 we had only 16 and 13 historical agents, respectively. Here the advantage over uniform rerunning was unreliable (Table~\ref{tab:gate}). Judged against an independent reference we did no better there than simply making one complete pass at the same cost in runs (Appendix~\ref{sec:matched}).

A run is a convenient but variable unit of expense. For the 35 SWE-bench Verified submissions for which we examined costs with a common scaffold, the 18\% of tasks run accounted for 22\% of the bill (Appendix~\ref{app:costs}). Finally, all our errors are relative to the score the benchmark would have assigned. How well that score predicts performance in use is outside the scope of this study.

\section{Conclusion}
\label{sec:conclusion}

In retrospect we could have specified a fifth of the tasks on either SWE-bench dataset and done reasonably well at four points. Had we made the same prescription for $\tau$-bench airline we should have missed by more than four points for well over half the agents. What we gained by using \method\ was a way of working out how much of each test to give, starting with the four points. On random splits we got within this allowance for 91--97\% of agents across the six tests.

We would attach some importance to the qualification about random splits. Where the later or the better agents were set aside for testing, we could still get close to 95\% coverage on both SWE-bench datasets by drawing tasks at random with unequal probabilities and estimating the error from the new agent's own record. There is a further choice to be made on Terminal-Bench 2.0 and Toolathlon, even if one insists on trying every task. By exercising some choice as to which to try again we saved roughly one execution in five for much the same accuracy as repeating them uniformly.

\label{page:main-last}

\clearpage
\subsection*{Reproducibility statement}
The material at \url{https://github.com/JundaHe/titrate-replication} includes, besides the code, the actual files from which we made the tables. We include the response matrices as well, since it is rather easy, starting with the same public records, to arrive at a different matrix (see Appendix~\ref{app:data}). For anyone wishing to repeat the comparisons, two details matter in particular. We used the same division of agents for the methods being compared, and modified the released implementations as described in Appendix~\ref{sec:baselines}.

\subsection*{Ethics statement}
We used published records of agent evaluations throughout. No human subjects or private data were involved. A possible misuse of our figures would be to take the number of tasks we saved on one set of agents as licence to omit as many on the next. For this reason we give the errors and the frequency with which we met the stated tolerance, including instances in which the calibration failed to transfer.

\bibliography{refs}
\bibliographystyle{iclr2027_conference}

\clearpage
\appendix
\makeatletter\@addtoreset{table}{section}\@addtoreset{figure}{section}\makeatother
\renewcommand{\thetable}{\thesection.\arabic{table}}
\renewcommand{\thefigure}{\thesection.\arabic{figure}}
\BeforeBeginEnvironment{tabular}{\begin{adjustbox}{max width=\textwidth}}
\AfterEndEnvironment{tabular}{\end{adjustbox}}
%
%
\section{The Model and the Budget Rules}
\label{app:background}
\subsection{Response model and implementation details}
\label{app:model-details}

It would make a difference to the fit if, for example, we regarded five attempts by one agent as the records of five agents of equal ability. In Equation~\ref{eq:repeat-irt} the five share a single $\delta_{ij}$. We therefore form the likelihood for the pair before integrating out $\delta_{ij}$, using 21-point Gauss--Hermite quadrature. We maximize the posterior for the abilities, difficulties, discriminations and scales $\sigma_j$. The priors are $\theta_i\sim\mathcal N(0,1)$, $\log a_j\sim\mathcal N(0,0.7^2)$, $b_j\sim\mathcal N(0,3^2)$, and a half-normal prior of scale 3 for $\sigma_j$.
For a new agent we integrate over ability on a grid. In predicting a further attempt on a given task we use what the previous attempts on that same task tell us about $\delta_{ij}$.

For a single attempt we have a separate 2PL fit. We alternate Newton steps for ability, difficulty and discrimination for 60 iterations, penalizing departures of discrimination from unity with weight $\lambda$ and clipping to $[0.4,2.5]$. For the test agent we take the mean and standard deviation of the fitted historical abilities as those of a normal prior, using 161 points between $-4$ and 4. There are in fact two choices of fit to be made here, one for deciding what to ask and one for predicting the score. We give the internal choice of $\lambda$ for each in Appendix~\ref{sec:lamrule}.

Once we have tried all the tasks we are in a position to ask how plausible the agent's record is under the fit. We use the log marginal likelihood per task,
\[
\ell_i=\frac{1}{N}\log\int\prod_j P(y_{ij}\mid\theta)\,\pi(\theta)\,d\theta.
\]
For comparison we make one division of the historical agents, fit on one part and compute $\ell$ on the other, sampling just one response per task. If the new agent falls below the fifth percentile of these values we revert to uniform order for half of each subsequent batch. We fixed both the fifth percentile and the fraction one half for Table~\ref{tab:gate}.

\begin{algorithm}[t]
\caption{The per-agent procedure for evaluating one agent to a score tolerance $\varepsilon$}
\label{alg:protocol-a}
\begin{algorithmic}[1]
\Require historical agents' records; tolerance $\varepsilon$; reliability level $1-\alpha$; task cap $K_{\max}=\min(N,200)$
\State Fit the selection and scoring models (Section~\ref{sec:adaptive}, Appendix~\ref{sec:lamrule}); learn the calibration factor $c_{1-\alpha}(\cdot)$ and the stopping bias by replay on the historical agents (Section~\ref{sec:stopping})
\State Initialize the posterior over $\theta_i$ from the prior fitted to the historical agents; $Q_i\gets\emptyset$; $K\gets0$
\Repeat
    \State $j\gets\arg\max_{j\notin Q_i} I_j(\hat\theta_i)$ under the selection model
    \State Run task $j$, observe $Y_{ij1}$; $Q_i\gets Q_i\cup\{j\}$; $K\gets K+1$; update the posterior over $\theta_i$
    \State Compute $\hat s_i$ (Equation~\ref{eq:main-score}) and the predicted error $u_i(K)$ under the scoring model
\Until{$c_{1-\alpha}\bigl(u_i(K)\bigr)\,u_i(K)\le\varepsilon$ or $K=K_{\max}$}
\State \Return $\hat s_i$ minus the stopping bias, and $K$
\end{algorithmic}
\end{algorithm}

\subsection{The 2PL model and maximum-information testing}

For ease of comparison with \fluid, which uses the same 2PL as we do, we give the calculation in our notation. The default in \atlas\ has a third parameter allowing for guessing. If agent $i$ has ability $\theta_i$ and task $j$ has difficulty $b_j$ and discrimination $a_j>0$, we have
\begin{equation}
    p_{ij}=\Pr(Y_{ijr}=1\mid\theta_i)=\sigma\!\left(a_j(\theta_i-b_j)\right),
    \qquad \sigma(x)=\frac{1}{1+e^{-x}}.
    \label{eq:2pl}
\end{equation}
It is only $\theta_i$ that we re-estimate in the course of a test. Taking the item parameters from the historical fit as given, the information supplied by item $j$ at $\theta$ is
\begin{equation}
    I_j(\theta)=a_j^2 p_j(\theta)\bigl(1-p_j(\theta)\bigr).
    \label{eq:fisher}
\end{equation}
We evaluate this expression at $\hat\theta_i$, administer the unused task giving the largest value and revise the estimate. If the first $K$ tasks form the set $Q_{i,K}$, the usual standard error is
\begin{equation}
    \se_i(K)=\Bigl(\sum_{j\in Q_{i,K}}I_j(\hat\theta_i)\Bigr)^{-1/2}.
    \label{eq:se}
\end{equation}

\paragraph{How the baselines fix the budget.}
A distinction between the papers and the software matters here. In running \fluid~\citep{hofmann2025fluid} one has to give $n_{\max}$. We could find no implementation in the release of the dynamic criterion discussed in the paper and have therefore omitted that comparison. For \atlas~\citep{li2025atlas} one can specify $\epsilon\in\{0.1,0.2,0.3\}$ and stop as soon as $\se_i(K)\leq\epsilon$, subject to a minimum of 30 items. None of these values specifies how good an ordering to expect. For a random subset we supply the size ourselves.

\paragraph{How the baselines treat repeated attempts.}
A pass rate will do for a random subset. For the adaptive IRT software we have to supply a zero or a one, even when we have several answers. One way round this difficulty is the binomial fit of \citet{ge2026agentpsych}. But if we condition only on ability and task parameters, two attempts by the same agent on the same task agree more often than independence would imply (Appendix~\ref{sec:c7}). We condition in addition on the pair effect, so that independence in Section~\ref{sec:repeat-irt} is conditional on $p_{ij}$.

\paragraph{Calibration of the stopping rule.}
\label{app:stop-details}
In constructing $c_{1-\alpha}(u)$ and estimating the bias in Section~\ref{sec:stopping} we make ten further divisions of the $n$ historical agents. On each occasion we put aside $\max(4,\lfloor n/4\rfloor)$ agents and fit on the remainder with the $\lambda$ for that division. If fewer than eight remain we omit the division (Appendix~\ref{sec:results-compress}). On those put aside we run Algorithm~\ref{alg:protocol-a} with the stopping test disabled.

One agent thus supplies a pair $(u,e)$ at \emph{every} count from $K=4$ through $K_{\max}$. We pool the ten sets of pairs and cut at the deciles of predicted error $u$. In each tenth we take the $(1-\alpha)$-quantile of actual error $e$ divided by $u$, putting $10^{-12}$ in the denominator if $u$ is smaller still. With fewer than 20 pairs in a bin we use the quantile for the whole pool. We leave the resulting steps as they stand, even where they go down, and extend the two end bins outwards.

The lower end merits some care. At $K=N$ we predict zero error. This is quite right for a test with one attempt per task. On Terminal-Bench 2.0 and Toolathlon we may have seen every majority vote and still be in error about the average over attempts. Dividing this error by $10^{-12}$ can make the factor in the lowest bin so large that we run the whole test.

We now go back over the very same records, this time stopping where the rule says to stop. Sort the signed errors there by the number of tasks used and divide into thirds. From a new agent's score we subtract the mean error for its third, using the overall mean if there are fewer than ten agents in that third. If we had to omit all ten divisions we have no factor and stop on $u$ alone.

\paragraph{Implementation of our procedure.}
The 2PL model is fitted by alternating maximum a posteriori updates for abilities and task parameters. The fit uses the quadratic
penalty $\lambda\sum_j(a_j-1)^2$ and restricts $a_j$ to $[0.4,2.5]$. The strength $\lambda$ is chosen from $\{1,3,10,30,100\}$ by
internal validation on the historical agents (Appendix~\ref{sec:lamrule}).

A test agent's ability is tracked on a 161-point grid over $[-4,4]$. The prior is a normal distribution fitted to the historical agents' abilities. Task selection evaluates the
Fisher information at the posterior mean. Reruns are allocated in batches of eight agent--task pairs.

The stopping rule runs at most $K_{\max}=\min(N,200)$ tasks. On SWE-bench Verified and Lite, an agent that has not stopped by then is returned at 200 tasks with its current estimate. Table~\ref{tab:stop} counts it at the cap.
We apply no exposure cap, which is a limit on how often a task may be selected.

The stopping rule returns the observed passes plus the posterior expected passes on the unrun tasks, divided by $N$, and then subtracts the stopping bias. The fixed-budget tables use Equation~\ref{eq:main-score} with the posterior mean of the ability. The task-level probabilities in the calibration comparisons of Appendix~\ref{sec:lamrule} instead average $p_j(\theta)$ over the posterior. The group-budget rule ranks agents by the posterior mean ability under the selection fit. Tables~\ref{tab:main}, \ref{tab:main20} and~\ref{tab:ttt} rank them by the predicted
full-benchmark score of Equation~\ref{eq:main-score}.

\subsection{Fitting task parameters from a single attempt}
\label{app:selection-estimation}

With only one response to each item, how far wrong might we be about the items themselves? On Terminal-Bench we could discard all but one attempt per pair and compare the resulting estimates with those from the complete record. The correlation was 0.982 for difficulty and 0.891 for discrimination. The latter was appreciably underestimated (1.407 as against 1.527), yet we could find little to choose between the rankings. At $K=5,10,20,40$ the largest difference in Kendall's $\tau$ was 0.007 and every interval included zero.

\section{Experimental Protocol}
\label{app:experiment-details}
To repeat a comparison one needs to know which agents were available for fitting, which answers a method could see, and what was counted as an answer. We give these particulars below, including the changes we had to make to the released software.
\subsection{Benchmarks, splits and experiments}
\label{app:protocol-core}

\subsubsection{Benchmarks and data sources}

For Terminal-Bench 2.0 it is important to distinguish the prescribed five attempts from the records actually available to us. There were between 3 and 10 per pair, with a median of 5~\citep{ge2026agentpsych}. For the two SWE-bench collections we used the published results~\citep{jimenez2023swebench}, and for CORE-bench Hard and $\tau$-bench airline the Holistic Agent Leaderboard~\citep{kapoor2025hal,siegel2024corebench,yao2024taubench}. For Toolathlon see Appendix~\ref{sec:toolathlon}. Table~\ref{tab:benchmarks} gives the dimensions of all six collections.

\subsubsection{Agent-level split protocol}

It may help to give the actual numbers behind the 75/25 division. Writing the number available for fitting first, we had 95/32 on Terminal-Bench 2.0, 130/44 on SWE-bench Verified, 63/21 on Lite, 49/17 on CORE-bench Hard and 35/12 on $\tau$-bench airline. We refer to these five as the \emph{design benchmarks}. We had made our design choices by the time we came to Toolathlon, where the 22 agents divide 16/6. We indicate in each analysis which collections enter it. We drew 30 divisions per benchmark and kept both sides of each division the same for all methods.

On the historical side we could use the entire record, including for the choice of margin in the group-budget calculation. On the test side the only answers available to a method were those it requested. In particular, by the time the first such answer arrived we had already settled on $K$ in the fixed and group-budget experiments. In a stopping experiment we had settled only on the rule. There is one exception to this division of the data. In Appendix~\ref{sec:crc} the other test agents in the split supply complete records for calibrating the conformal multiplier.

Consider a Terminal-Bench 2.0 record with three successes in five attempts. Towards the official score in Equation~\ref{eq:truth-score} this task contributes a pass rate of $3/5$. To a program expecting one binary answer we supply a one, the majority label. We count ties as passes. We do this throughout the single-attempt comparison because the released baselines require binary responses, except that the random subset in Table~\ref{tab:operating} gets the pass rate over all attempts it ran.

In Appendix~\ref{sec:results-rerun-alloc} the method can instead ask for an attempt at a time, drawn without replacement. For 94.8\% of pairs there are exactly the prescribed five attempts. Three submissions have about ten per task and 227 pairs have only three or four. We use all available attempts of each pair in calculating its reference rate, so a method exhausting that record recovers the rate exactly.

\subsubsection{Experiments}

For SWE-bench Verified and Lite, CORE-bench Hard and $\tau$-bench airline we have one answer to a task. Our principal question concerns the score. Having seen a tenth or a fifth of the answers, how nearly can we predict the fraction correct on the entire test? For every method furnishing such a prediction we took the mean of the absolute errors. A tenth of a short test can amount to very few questions indeed. Since our group rule never chose fewer than four we have confined all results below four to the appendix, whichever method gave them.

We also asked how well we could put the agents in order after a tenth of the tasks, using Kendall's $\tau$ as in the papers on \fluid\ and \atlas. We could then vary the information available to us in two ways. We could keep just $m$ of the historical agents and ask how small $m$ could be before we lost more than half a percentage point in score prediction. Or, where dates were available, we could insist that every agent used for fitting had actually preceded those under test (Section~\ref{sec:shift-results}). Finally we checked how often a group given a budget in advance attained the ranking quality requested of it.

On Terminal-Bench 2.0 we can buy another answer to a question already asked. We charged one run for each answer drawn without replacement from the record for that agent and task. In one comparison we let each baseline try its chosen tasks once or give each the prescribed five attempts. We tried ours once and decided which to repeat. In the other comparison we gave everybody precisely the same start, one attempt at each of the 89 tasks. Only the disposition of the remaining runs was left to each method. We had specified the criteria for judging these decisions before making the comparison.

\paragraph{Where \atlas\ could not be run.}
On Terminal-Bench 1.0 we had 15 agents with which to fit the 3PL for 80 tasks. On all six divisions we tried, \texttt{mirt} stopped with the message \texttt{Could not invert orthogonal complement matrix}. We have consequently left \atlas\ out altogether for this release. We had the same difficulty on two of fifteen divisions of Terminal-Bench 4.0. On $\tau$-bench airline the fit failed twice in 30 tries, as indicated in the main tables. Where we could obtain some fits we report these alone. We left the authors' fit, adaptive procedure and estimator intact. It is important here to distinguish failure of the fit itself from failure of the subsequent $M_2$ diagnostic, which we allowed to fail. For this change and the correction to the loop over blocks see Appendix~\ref{sec:baselines}.

\paragraph{Additional releases.} We had left three further collections untouched during design and draw on them in parts of the appendix. The largest in tasks is SWE-bench Full, with 2294 for 24 agents. On Terminal-Bench 1.0 we have 80 for 20 agents and on 4.0 only 66 for 18. We also have 22 agents on 2.1.

\paragraph{What was fixed before running.} Adoption criteria were written before each experiment was run.

\subsection{Baselines: authors' released code}
\label{sec:baselines}

We have made a good many comparisons. The ones for which we make a joint allowance are those of score error with \atlas\ and with random selection, on the four single-attempt tests. Counting all budgets of four tasks or more gives 36 paired comparisons to which we apply Holm's correction. The other 95\% bootstrap intervals are individual intervals, marked as such. A failure to detect a difference would hardly establish equivalence.

Wherever possible we used the programs distributed with the papers. Two qualifications to this description are that we constructed the CTT subset ourselves and added an equating step to the published mid-range filter. We give the details, including changes to the programs, below.
\begin{itemize}
    \item \textbf{Random.} We varied the size of the sample in \fluid's \texttt{random\_accuracy}, drawing once for the whole group and taking each agent's pass rate on the draw.
    \item \textbf{\fluid}~\citep{hofmann2025fluid}. We used \texttt{fluid\_benchmarking} at commit \texttt{d704b14} of \texttt{allenai/fluid-benchmarking}. For the item fit we ran \texttt{irt/fit\_irt\_model.py} (py-irt, 2PL with hierarchical priors). As in the authors' experiment script we started each agent at the mean ability of the historical agents. Thereafter we used the maximum a posteriori (MAP) estimate and chose the item giving most information, varying $n_{\max}$.
    \item \textbf{\atlas}~\citep{li2025atlas}. We added our benchmarks to the configuration tables at commit \texttt{c0bc19b} of \texttt{Peiyu-Georgia-Li/ATLAS}. The R programs first fit a 3PL with \texttt{mirt}, link the parameters and administer the test with \texttt{catR}. On tests longer than 110 items we followed the authors in fitting blocks of about 105 and using their linking script. Selection is random amongst the five items giving most information at the posterior mean (EAP) estimate of ability.

    Two minor difficulties arose in running the scripts. In R, if \texttt{x} has length one, \texttt{2:length(x)} still includes 2. Thus, precisely when there was only one block to link, the program tried to read a second one. We corrected the loop boundary. Also, by the time \texttt{mirt} computes the $M_2$ diagnostic the fit is complete but the parameters have yet to be written out. With very few agents a matrix inversion in this diagnostic could fail and we would lose the fit. We allowed the script to proceed in this event. Neither change alters the fit, the test or the estimator.

    For stopping we used the authors' $\epsilon\in\{0.1,0.2,0.3\}$. The standard error must fall to $\epsilon$, subject to a minimum of 30 and a maximum of 500 items. How then can we report results for fewer than 30? For a fixed budget we switched off the threshold, took the first $K$ choices for each agent and applied \texttt{04\_pirt\_accuracy.r} unchanged. The minimum pertains only to their stopping experiment.

    There is one point about interpreting the output of this last script. It reports a rate on the items left after dropping those on which the historical agents were unanimous. We multiplied by the number left, added one for each discarded item on which they had all succeeded, and divided by $N$. We used this conversion throughout, including for ranking in Tables~\ref{tab:ttt} and~\ref{tab:main}. We had allowed for the possibility of no estimate being returned by crediting \atlas\ with the true score in that event. In fact we never had occasion to do so.

    \item \rev{\textbf{CTT subset.} This is a fixed subset built with classical test theory and no IRT. Tasks are grouped into five strata by their pass rate among the historical agents. Within each stratum, we keep the tasks whose outcomes have the highest point-biserial correlation with the historical agents' full scores. Each stratum contributes in proportion to its size. All test agents of a split share these tasks. The score is predicted by a linear regression of the full-benchmark pass rate on the subset pass rate, fitted on the historical agents.}
    \item \textbf{Mid-range static subset}~\citep{ndzomga2026efficient}. Retaining items with pass rates between 30\% and 70\%, as in the original filter, would leave us with no say in the size of the subset. We took instead the $K$ rates nearest a half, as measured on the historical agents, and gave everyone in the test group those items. We kept the original rule of ranking by the raw fraction passed. For estimating a score this fraction can be a long way out (14--18 points at a tenth of the test). The score columns therefore give the result of equating by linear regression as for the CTT subset.
    \item \textbf{\ptairt}~\citep{duan2026ptairt}. Since we lack trajectories for some of the agents we ran \texttt{pta/} in its no-trajectory mode, supplying our response matrices and 30 splits. We retained the frozen hyperparameters and stratified training subset. Of the budgets available (5--90\%) we read off the nearest to 10\% and 20\%.
    \item \textbf{tinyBenchmarks}~\citep{polo2024tinybenchmarks}. Here it was the length of training that gave trouble. At the default 2000 epochs the fit diverged on all 30 CORE-bench Hard splits, 16 of 30 on $\tau$-bench airline and 25 of 30 on Lite. We settled in advance on one change for all benchmarks, namely 300 epochs. Even so we lost seven Lite splits and the figures for Lite refer to the remaining 23.

    In all other respects we followed \texttt{felipemaiapolo/tinyBenchmarks}. Their validation split determines which of 5 and 10 dimensions to use for the 2PL fit (\texttt{py-irt}, hierarchical priors, learning rate 0.1). Weighted $k$-means on the historical responses supplies the anchors. We report \texttt{gp-IRT}, taking $\lambda$ from \texttt{get\_lambda}.

    \item \textbf{Ours.} For our own entry we estimated the ability prior afresh from the historical agents of the benchmark in question. Given the regularized 2PL fit we took the item giving most information at the current EAP estimate of ability (Section~\ref{sec:adaptive}), however often that item had been used for other agents. Where we had no count prescribed for the comparison we took the count from Section~\ref{sec:certificate}.

\end{itemize}

In working out the score for \method\ we need only fill in the blanks. We leave every answer we have actually seen in place and enter a probability wherever we have yet to ask a question. Averaging the completed row gives Equation~\ref{eq:main-score}.

\subsection{Data construction and reproduction protocol}
\label{app:data}

In making up the matrices we kept a column for every task, since we require earlier responses even on tasks the test agent never gets to see. It is the rows (agents) which we divided afresh on each of 30 occasions, using a common division for all methods.

As a check on the indexing, the Terminal-Bench 2.0 matrix has 127 rows (95 for fitting and 32 for testing) and 89 columns. Five observations per cell would give 445 runs per row. This is indeed the median, though individual totals range from 427 to 890. In computing the reference we average what is actually in each cell. The following four matrices have a single response per cell. Giving the dimensions followed by the division of rows, we have SWE-bench Verified $174\times500$ (130/44), Lite $84\times300$ (63/21), CORE-bench Hard $66\times45$ (49/17) and $\tau$-bench airline $47\times50$ (35/12).

One must redo the stratification by difficulty and the 2PL fit after dividing the rows, using only the historical part. Start an adaptive test with the whole test row concealed and uncover entries as requested. For a group budget one must have fixed $K$ before uncovering the first entry. Only after scoring do we use the complete test row to obtain the reference rate and hence Kendall's $\tau_b$.

\section{Detailed Results}
\label{app:more-results}
There are two ways of counting the work in the following comparisons. For Appendix~\ref{sec:part-single} keep a tally of the tasks. Here we consider prediction, the cost of insisting on a guarantee, the number of earlier agents required and the choice of a budget in advance. Most of these comparisons concern a single attempt per task. We specify the tests in each table. In Appendix~\ref{sec:part-repeat} keep a tally of attempts instead. This distinction matters on Terminal-Bench and Toolathlon, where we may go back to a task.
\subsection{Task-level estimation}
\label{sec:part-single}

\subsubsection{Predicting each test agent's full-benchmark score}
\label{sec:results-score}

An agent's rank can change merely because we include another agent in the comparison. Its score cannot. We therefore asked each method capable of supplying a score to estimate the fraction of the whole test the agent would pass, having seen a tenth or a fifth of it. For our entry we credited the successes already in hand and added up the probabilities of success on the remainder.

Consider the entry 2.34 for Verified in Table~\ref{tab:main}. Having asked 50 questions we were out, on average and disregarding sign, by the equivalent of about 12 answers on the 500. In the same units of percentage points \atlas\ was out by 2.56 and a random sample by 5.65. On Lite the corresponding error for our procedure was 2.38, or about seven answers in 300.

We did the comparison also at 5\%, 30\% and 50\%. Of the five budgets in Table~\ref{tab:score_full} for each of the four tests with single attempts, two entries in all fall below four tasks. Omitting these for everybody leaves 18 comparisons apiece with random sampling and with the strongest competitor, the p-IRT estimate of \atlas. On $\tau$-bench we had to use the 28 divisions on which the latter fit succeeded out of 30. Our error was significantly smaller in all 18 comparisons with random sampling and in 17 with \atlas\ before correction. Applying Holm's correction jointly to the 36 comparisons cost us one of the latter, CORE-bench Hard with four tasks (uncorrected $p=0.029$). The two inconclusive comparisons with \atlas\ were both on CORE, at four and nine tasks. In neither was our error larger.

One can read the same curves in the other direction. How far along the task axis must we go before the mean absolute error falls below four points, three points or two? We interpolated on the mean curve for the 30 divisions, just as for ranking in Table~\ref{tab:ttt}. For example, on Lite we reached three points with 20 tasks, where \atlas\ took 32 and random selection 117. To get to two points took us 40 tasks and \atlas\ 73. We ran out of observations for the random sample at half the test. By then it had yet to get to two points. Within the same range random selection failed to get to four on CORE-bench Hard and $\tau$-bench airline, and \atlas\ to three on CORE-bench Hard.

Of the 15 combinations of benchmark and target in this exercise, three defeated all the methods. We had the smallest count in 11 and \atlas\ in the remaining one, subject to two qualifications. On Verified at four points \atlas\ was already there at the first count its program exposed. We cannot establish a saving there. We have a reading for every integer count for our procedure but only five budgets for the baselines. On Terminal-Bench 2.0 at four points the apparent tie at 11 is due to rounding (10.8 and 11.4). Of 30 comparisons with individual baselines we required significantly fewer tasks in 19 and significantly more in none. We did not test the censored comparison.

The case in which we lost is instructive. On Terminal-Bench 2.0 \atlas\ got to two points at 43 tasks. We never got there within half the test. At 44 tasks the errors were 2.03 for us and 1.96 for \atlas. Both of us had all the attempts on each selected task reduced to a majority vote. This is a fair comparison in tasks, but hardly the way we would spend 220 runs on this test. Allowed to spend them one at a time, we obtained 0.76 points with 223 runs (Section~\ref{sec:results-runs}), as against the 1.96 with 220.

A few conventions in Table~\ref{tab:tts} deserve mention.
\begin{itemize}[leftmargin=*]
\item We averaged over the 30 splits before interpolating between successive budgets. After $\pm$ we give half a 95\% interval obtained by resampling the splits. We put the smallest count in bold and add a dagger to a competitor's count if we required significantly fewer tasks.
\item Occasionally we could see only one end of the comparison. If the very first count $K$ allowed by a released program sufficed, all we could say was $\leq K$, without an interval. At the other end we went as far as half the tasks with every method. We write n.r.\ if even the lowest point on the mean curve was too high. Where this happened to us all we left out the row, namely at two points on CORE-bench Hard and at three and two on $\tau$-bench airline.
\item For Terminal-Bench 2.0 we all had the same information for the price of a task, namely the majority verdict over all its recorded attempts.

\end{itemize}

\begin{table}[t]
\centering\small
\begin{tabular}{llccc}
\toprule
Benchmark & Target & Random & \atlas & \method \\
\midrule
SWE-bench Verified & error $\leq 4$ & 86 $\pm$ 12$^\dagger$ & $\leq$ 25 & \textbf{13 $\pm$ 1} \\
 & error $\leq 3$ & 119 $\pm$ 19$^\dagger$ & 34 $\pm$ 4$^\dagger$ & \textbf{24 $\pm$ 3} \\
 & error $\leq 2$ & 213 $\pm$ 29$^\dagger$ & 100 $\pm$ 7$^\dagger$ & \textbf{75 $\pm$ 7} \\
\midrule
SWE-bench Lite & error $\leq 4$ & 76 $\pm$ 19$^\dagger$ & 15 $\pm$ 1$^\dagger$ & \textbf{10 $\pm$ 2} \\
 & error $\leq 3$ & 117 $\pm$ 20$^\dagger$ & 32 $\pm$ 5$^\dagger$ & \textbf{20 $\pm$ 3} \\
 & error $\leq 2$ & n.r.$^\dagger$ & 73 $\pm$ 8$^\dagger$ & \textbf{40 $\pm$ 3} \\
\midrule
CORE-bench Hard & error $\leq 4$ & n.r.$^\dagger$ & 16 $\pm$ 2$^\dagger$ & \textbf{12 $\pm$ 1} \\
 & error $\leq 3$ & n.r.$^\dagger$ & n.r.$^\dagger$ & \textbf{17 $\pm$ 1} \\
\midrule
$\tau$-bench airline & error $\leq 4$ & n.r.$^\dagger$ & n.r.$^\dagger$ & \textbf{20 $\pm$ 2} \\
\midrule
TB 2.0 & error $\leq 4$ & n.r.$^\dagger$ & 11 $\pm$ 1 & \textbf{11 $\pm$ 1} \\
 & error $\leq 3$ & n.r.$^\dagger$ & 19 $\pm$ 2 & \textbf{18 $\pm$ 2} \\
 & error $\leq 2$ & n.r. & \textbf{43 $\pm$ 2} & n.r. \\
\bottomrule
\end{tabular}
\caption{\textbf{Tasks per test agent needed to bring the score error below 4, 3 and 2 percentage points.} Bold marks the fewest tasks before rounding, and n.r.\ means that the target is not reached. $^{\dagger}$ marks a baseline entry where our method needs significantly fewer tasks.}
\label{tab:tts}
\end{table}

\subsubsection{Tasks needed under one guarantee for every method}
\label{sec:crc}

Imagine that we have agreed to be wrong by more than $\varepsilon$ on at most one new agent in twenty, in probability. How many tasks would we now have to buy? For a comparison on these terms we need some complete records that we have kept out of the item fit. We shall use the agents concerned solely for calibration. We also need a way of making our procedure more or less cautious. For this purpose a single multiplier $c$ will serve in place of the ten empirical factors of Section~\ref{sec:stopping}. Try stopping the first time $c\,u_i(K)\le\varepsilon$. For conformal risk control~\citep{angelopoulos2024crc} we go back over the record of each calibration agent $i$, let the procedure run as it would have done at this value of $c$, and enter a loss

\[
  L_i(c)=\mathbf{1}\bigl\{\,|\hat s_i(K_i(c))-s_i|>\varepsilon\,\bigr\},
\]
where $K_i(c)$ is the count at which we actually stopped on that record. A later answer might of course have made a good estimate worse. We therefore replace each loss by the largest loss at that or any larger multiplier, working back from the right. At $c=\infty$ we take all the tasks. With $n$ records our choice is
\[
  \hat c=\min\Bigl\{c:\ \tfrac{1}{n+1}\bigl(\textstyle\sum_{i=1}^{n}L_i(c)+1\bigr)\le\alpha\Bigr\}.
\]

One might object that we have used the answers to decide how many answers to use. But it is precisely the error at this data-dependent stopping time that we have charged in the loss. The same device occurs in risk-controlled early exiting and risk-constrained stopping for sequential agents~\citep{ringel2024early,jazbec2024fastsafe,wu2026safetostop}. Provided the calibration agents and the next agent are exchangeable and none entered the item fit, the chance of exceeding $\varepsilon$ at stopping is at most $\alpha$. The probability refers to a draw of an agent. It says nothing conditional on the identity of a particular agent.

None of the baselines comes with such a guarantee. We can, however, apply the argument to a baseline without touching its internals. For $c$ substitute the number of tasks, restricting the choice to the counts at which we have actually evaluated the program and taking the same running maximum. We extended the official \atlas\ estimate in steps of 5\% to the full test. For \fluid\ and the CTT subset we already had results that far out. Our last observations for \ptairt\ and tinyBenchmarks were at a half and a fifth respectively. These restrictions apply to this sensitivity check alone.

Where are we to find enough complete records? In practice one might keep back a series of recent submissions. In the experiment we could borrow all the other test agents in the split whenever we came to score one of them. We had used only historical agents to estimate the task parameters, choose $\lambda$ and replay the default procedure. Thus on Verified we had 44 test agents of whom we could spare 43, on Lite 21 of whom we could spare 20, on CORE-bench Hard 16 out of 17 and on $\tau$-bench airline 11 out of 12.

The extra one in the numerator above makes quite a difference here. Even with no misses we are left with $1/(n+1)$, so that we need $n\ge\lceil1/\alpha\rceil-1$. At $\alpha=0.05$ this means 19 agents. We therefore give results for the two smaller tests only at $\alpha=0.10$. If no finite $c$ suffices we pay for all $N$ tasks, as happened for up to 29\% of agents on Lite and 39\% on CORE-bench Hard. Where a baseline ran out of grid first, we charged the last count and marked the lower bound by $>$ or $\geq$. Such entries have yet to meet the requirement. On Terminal-Bench 2.0 even having the majority vote on every task need not give the average over attempts. We therefore omitted this test for all methods.

What price have we paid for the guarantee? At four points on Verified and Lite we used to stop after 112 and 63 tasks respectively, covering 0.94 of the test agents (Table~\ref{tab:stop}). To guarantee 0.95 we now require 179 and 121. For the same assurance \fluid\ requires 192 and 143, and \atlas\ 192 and 165. Tighten the tolerance to two points and our counts go up to 283 and 202 against 371 and 235 for \fluid.

We made twelve such comparisons, counting each combination of benchmark and $\varepsilon$ separately (Table~\ref{tab:crc}). In every one we needed fewer tasks than any competitor able to give the guarantee. The differences reached significance in eleven cases for \atlas\ and ten for \fluid. We could, however, have done almost as well by fixing our own count beforehand with the same calibration. The entry under \emph{Ours, fixed $K$} is always within a tenth of the count for stopping and on two occasions is actually smaller.

In parentheses we give the proportion of test agents for whom we came within $\varepsilon$. At 0.95 this ranged from 0.96 to 0.97 and at 0.90 from 0.93 to 0.97. A dagger denotes a significant excess over our task count. Where the grid ended at $K$ without our obtaining the guarantee for a method we write $>K$. Where we obtained it for at least half the agents but fell short for some, we charged each of the latter the last count on the grid. The resulting mean is only a lower bound, hence the notation $\geq K$.

\begin{table}[t]
\centering\small
\setlength{\tabcolsep}{4pt}
\caption{\textbf{Tasks needed for the same guarantee.} Every method is calibrated by the same conformal risk control on the same held-out agents. $^\dagger$ marks significantly more tasks than \method.}
\label{tab:crc}
\begin{tabular}{llc cc ccccc}
\toprule
Benchmark & $1-\alpha$ & $\varepsilon$ & \method & Ours, fixed $K$ & \fluid & \atlas & CTT subset & \ptairt & tinyBench. \\
\midrule
Verified (500) & 0.95 & 4 & \textbf{179} (0.96) & 176 & 192 & 192 & 401$^\dagger$ & $>$250 & $>$100 \\
 &  & 3 & \textbf{227} (0.96) & 234 & 274$^\dagger$ & 257$^\dagger$ & 441$^\dagger$ & $>$250 & $>$100 \\
 &  & 2 & \textbf{283} (0.96) & 306 & 371$^\dagger$ & 345$^\dagger$ & $\geq$472$^\dagger$ & $>$250 & $>$100 \\
\midrule
Lite (300) & 0.95 & 4 & \textbf{121} (0.97) & 130 & 143 & 165$^\dagger$ & 232$^\dagger$ & $>$150 & $>$60 \\
 &  & 3 & \textbf{154} (0.97) & 158 & 197$^\dagger$ & 207$^\dagger$ & 260$^\dagger$ & $>$150 & $>$60 \\
 &  & 2 & \textbf{202} (0.96) & 196 & 235$^\dagger$ & $\geq$239$^\dagger$ & 284$^\dagger$ & $>$150 & $>$60 \\
\midrule
CORE (45) & 0.90 & 4 & \textbf{32} (0.95) & 34 & 36$^\dagger$ & $\geq$39$^\dagger$ & 41$^\dagger$ & $>$22 & $>$9 \\
 &  & 3 & \textbf{34} (0.95) & 35 & 38$^\dagger$ & $\geq$40$^\dagger$ & 43$^\dagger$ & $>$22 & $>$9 \\
 &  & 2 & \textbf{39} (0.97) & 40 & 42$^\dagger$ & $\geq$43$^\dagger$ & $\geq$43$^\dagger$ & $>$22 & $>$9 \\
\midrule
$\tau$-bench (50) & 0.90 & 4 & \textbf{39} (0.93) & 40 & 45$^\dagger$ & 45$^\dagger$ & 47$^\dagger$ & $>$25 & $>$10 \\
 &  & 3 & \textbf{42} (0.93) & 43 & 49$^\dagger$ & 47$^\dagger$ & 48$^\dagger$ & $>$25 & $>$10 \\
 &  & 2 & \textbf{43} (0.94) & 44 & 50$^\dagger$ & 48$^\dagger$ & $>$48 & $>$25 & $>$10 \\
\bottomrule
\end{tabular}
\end{table}

\subsubsection{Historical data needed for score prediction}
\label{sec:results-compress}

We can thin the training set without changing the examination. For each of the 30 random 75/25 divisions we kept the test agents fixed, shuffled the historical rows and took successively the first 5, 15, 20, 30 and all rows where available. In particular the five in the first fit occur again in the second. At each stage we refitted the item parameters and chose the penalty anew from just those rows (Section~\ref{sec:adaptive}). We allowed approximately a tenth of the tasks per test agent.

Take Toolathlon as an example of how to read Table~\ref{tab:history-current}. With five agents to learn from we missed the score by 5.08 percentage points on average in absolute value. With 15 we missed by 4.31 and with all 16 by 3.95. One might conclude that we could spare the sixteenth agent at a cost of less than half a point. Yet we have only six test agents per split. Pairing each reduced pool with the full one (size in parentheses) and bootstrapping the 30 splits gives an upper 95\% bound of 0.77 points on the excess MAE at 15. We required this bound to fall below half a point and to stay below it at every larger size tried. On Toolathlon we cannot even try 20 or 30. On Verified and Terminal-Bench we could go down to 15 and on Lite to 20. On neither CORE nor $\tau$-bench could we consistently dispense with any of the pool by this criterion. There we are trying to infer a whole score from just 4--5 observations on the new agent, however much we may know of its predecessors.

\begin{table}[t]
\centering\footnotesize
\setlength{\tabcolsep}{5pt}
\begin{tabular}{lrrrrrr}
\toprule
Benchmark & Tasks & 5 agents & 15 & 20 & 30 & Full pool \\
\midrule
SWE-bench Verified & 50 & 4.76 & 2.54 & 2.46 & 2.34 & 2.34 (130) \\
SWE-bench Lite & 30 & 4.53 & 2.79 & 2.59 & 2.43 & 2.38 (63) \\
CORE-bench Hard & 4 & 10.16 & 7.97 & 7.42 & 7.58 & 6.91 (49) \\
$\tau$-bench airline & 5 & 9.24 & 8.07 & 7.35 & 7.89 & 7.58 (35) \\
Terminal-Bench 2.0 & 9 & 7.90 & 4.48 & 4.38 & 4.21 & 4.43 (95) \\
Toolathlon & 11 & 5.08 & 4.31 & -- & -- & 3.95 (16) \\
\bottomrule
\end{tabular}
\caption{\textbf{Score error with fewer historical agents.} Entries are MAE in percentage points at a fixed budget of about 10\% of the tasks, which is given in the \emph{Tasks} column. The size of the full pool is in parentheses, and -- marks a pool size that the benchmark does not have.}
\label{tab:history-current}
\end{table}

\paragraph{Prediction and calibration are different questions.} There is no observation of stopping coverage in this experiment. Nor would we take the minimum of 12 agents in our code as evidence that 12 will do for 95\% coverage. We need eight to fit and four to leave out merely to make an internal division. Whether the agents so obtained are representative is another matter. With no past responses at all we can start the randomized procedure with a uniform draw (Appendix~\ref{sec:active}).

\subsubsection{A budget fixed before the agent runs}
\label{sec:results-calibration}

Suppose we should like Kendall's $\tau$ to be at least 0.85 on 98 occasions out of a hundred. On Verified we would have put down 31 tasks per agent on average and on Lite 57, before trying any member of the group. We actually got to 0.85 in fractions 0.97 and 0.90 of the divisions respectively.

There are two rather different senses in which this prescription might be said to work. We can certainly quote a price in tasks in advance, since the whole calculation uses earlier records. With \fluid\ we should have had to supply this number ourselves and with \atlas\ to wait until the test was under way. How nearly we shall get the reliability we asked for is less certain.

Read each entry in Table~\ref{tab:calibration} as a pair, first for a request of 0.95 and then for 0.98. We give the fraction of the 30 held-out divisions on which we attained $\tau^*$, with the mean numbers of tasks prescribed in parentheses. For 0.95 we fell short in 15 of the 20 benchmark--target combinations, by as much as 0.18. The range was 0.77 to 0.97 and the pooled figure 0.883. We have only 30 internal divisions from which to judge a rather extreme quantile. This might account for the discrepancy, though we did not test the explanation. Asking for 0.98 gave 0.80 to 1.00, averaging 0.928, with 18 of 20 at or above 0.90. We would use this latter prescription where reliability matters. One can work out the extra expense beforehand from the same records (median 12\%, at most 20\%). Throughout we quote what we attained.

We should be much less inclined to rely on this calculation for a later crop of submissions. We ordered Verified, Lite and Terminal-Bench 2.0 by date as in Section~\ref{sec:shift-results}. Taking the first 50\%, 55\%, \ldots, 75\% in turn for fitting, we tested on the next 25\%. The later agents tended to be better, and the spread of earlier abilities proved a poor guide to the correlation obtainable. At 0.95 we succeeded at only one to four of the six dates, i.e., 0.17 to 0.67 in steps of one sixth over the four targets and three benchmarks. Dividing by date internally as well brought us back only to 0.83 on Terminal-Bench 2.0 and 0.67 on Lite, at 1.2 to 2.9 times the task count.

\begin{table}[t]
\centering\small
\setlength{\tabcolsep}{4pt}
\begin{tabular}{lcccc}
\toprule
Benchmark (test agents) & $\tau^*=0.75$ & $0.80$ & $0.85$ & $0.90$ \\
\midrule
TB 2.0 (32) & 0.97 / 0.97 (5 / 6) & 0.97 / 1.00 (8 / 9) & 0.83 / 0.90 (14 / 15) & 0.87 / 0.97 (33 / 38) \\
Verified (44) & 0.90 / 0.93 (8 / 8) & 0.80 / 0.90 (12 / 14) & 0.93 / 0.97 (26 / 31) & 0.77 / 0.90 (100 / 112) \\
Lite (21) & 0.90 / 0.93 (22 / 26) & 0.97 / 0.93 (34 / 39) & 0.87 / 0.90 (52 / 57) & 0.90 / 1.00 (92 / 107) \\
CORE (17) & 0.87 / 0.90 (15 / 16) & 0.83 / 0.93 (18 / 20) & 0.87 / 0.90 (24 / 27) & 0.87 / 0.93 (32 / 34) \\
$\tau$-bench (12) & 0.97 / 0.97 (34 / 37) & 0.97 / 0.97 (39 / 40) & 0.87 / 0.87 (42 / 44) & 0.77 / 0.80 (45 / 46) \\
\bottomrule
\end{tabular}
\caption{\textbf{Realized reliability of the group-budget rule.} Each entry gives the realized reliability at stated levels 0.95 and 0.98. The mean numbers of tasks fixed in advance are in parentheses.}
\label{tab:calibration}
\end{table}

\subsection{Attempt-level allocation: Terminal-Bench 2.0 and Toolathlon}
\label{sec:part-repeat}

For what follows one has to charge a method for a run even if the answer is subsequently outvoted. On Terminal-Bench 2.0 we can spend up to five runs on an item. With a program accepting a single bit per item we can either supply the first answer and pay for one run, or take the majority and pay for five, the number laid down in the protocol.

\subsubsection{Runs needed against every baseline}
\label{sec:results-runs}

\begin{figure}[t]
\centering
\includegraphics[width=0.62\textwidth]{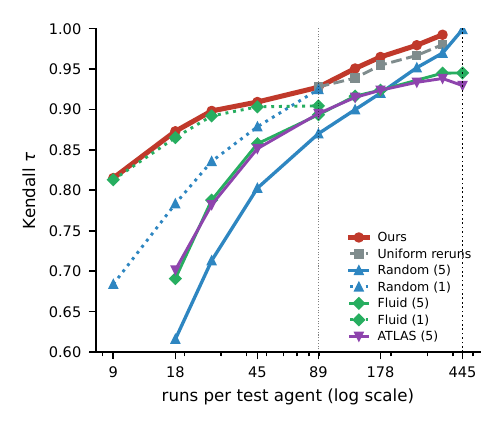}
\caption{\textbf{Ranking quality against runs per test agent, Terminal-Bench 2.0.} For random subsets, \fluid\ and \atlas, the number in parentheses is the attempts run per selected task. Dotted lines run each task once, and solid lines run all five recorded attempts. Ours runs each task once up to 89 runs and then allocates reruns. Uniform reruns runs whole passes over the tasks. The official
protocol spends 445 runs.}
\label{fig:runs}
\end{figure}

With 45 runs to spend, would it pay to do nine tasks thoroughly? In Figure~\ref{fig:runs} we tried this with \fluid\ and obtained $\tau=0.858$. Asking 45 different questions once apiece gave 0.903. For our procedure the corresponding figures were 0.858 and 0.909. Every method we tried did better by spreading the runs over more tasks at these small allowances.

We include random subsets, uniform reruns and \atlas\ in the figure. Below 89 runs our best results, one attempt per task, were also the best at each count across methods. At 89 there is hardly anything to choose between uniform rerunning and our procedure (0.928 against 0.927). Both have just completed a pass. Thereafter we can choose where to go back (Section~\ref{sec:results-rerun-alloc}). We obtained 0.951 at 134 runs, 0.965 at 178 and 0.992 at 356, leading at every count above 89.

We should have liked to give all the programs the fraction of attempts successful. This proved possible only for the random sample. \fluid\ rejects anything other than zero or one and the adaptive test in \atlas\ has a binary response model. With the fraction, the five-attempt random sample was the best of the subset methods, though still behind uniform rerunning of the full set (Table~\ref{tab:reruns_alloc}). At $R=134,178,267,356$ one can afford $\lfloor R/5\rfloor=26,35,53,71$ tasks respectively. Reading in this order we obtained 0.900, 0.920, 0.952 and 0.970 for the random sample, short of our figures by 0.051, 0.045, 0.027 and 0.022. Thus to equal our 134-run result took the random sample about twice as many runs (267).

There is an interesting difference even at the right-hand end of the curves. With all 89 tasks the random sample averaging all attempts must reproduce the official order. With the majority votes the correlations for \fluid\ and \atlas\ at 445 runs were still only 0.945 and 0.929.

For the score comparison we charged five runs for a majority vote (the actual mean was 5.1) and one for each attempt we drew separately. At 90, 135 and 220 runs \atlas\ missed by 3.04, 2.47 and 1.96 percentage points. At nearly the same expense, 89, 134 and 223 runs, we missed by 2.05, 1.36 and 0.76, or roughly two fifths to two thirds as much. We needed about 120 runs to get to 1.96. What we gain here is the use of the separate answers which went into the vote.

Against random selection with the fraction passed, our ordering was better on 29 or 30 of the 30 divisions at each budget. Against uniform rerunning with the attempt average, the differences in $\tau$ between 134 and 356 runs were 0.010 to 0.013 in our favour (Table~\ref{tab:reruns_alloc}). All the paired 95\% intervals for these comparisons excluded zero.

\subsubsection{Deciding reruns}
\label{sec:results-rerun-alloc}

Suppose we have just completed a pass over Terminal-Bench 2.0. For each of the 89 tasks we have in hand one answer from the agent. What should we do with the next run? In replay we simply drew another answer without replacement from the records for whichever task we chose. We gave each of five procedures the same first answers and the same number of further draws, charging for the original 89 as well.

Two of the five need make no choice at all. We can go round evenly, taking the mean of the answers so far for each agent on each task (\emph{Uniform, pair mean}), or score the very same work with our model (\emph{Uniform, model estimate}). Once we have seen an agent both succeed and fail at a task we might prefer to settle such cases first (\emph{Mixed pairs first}). Alternatively we can let a model decide where to return. We tried this both on the assumption that the attempts were independent (\emph{Binomial 2PL}) and with \method\ (\emph{Ours}), choosing the greatest expected reduction in variance in Equation~\ref{eq:voi}.

For four illustrative allowances see Table~\ref{tab:reruns-fixed}. In Table~\ref{tab:reruns_alloc} one can follow the whole comparison by reading across a row as the allowance per agent increases. We give the mean absolute departure from the official score in percentage points over 30 splits, marking with a dagger those errors significantly greater than ours. Below these figures we give Kendall's $\tau$, the fraction of close pairs we ordered correctly (official scores less than 0.03 apart) and the coverage of our nominal 90\% interval.

It is worth looking first at the last two columns of Table~\ref{tab:independent-ref}. At $2N$ we have no choice left, since for this comparison we allowed ourselves only two attempts on each of the $N$ tasks. Even an ordinary succession of complete passes (columns headed \emph{Pass}) must then have used exactly the same observations. We judged both estimates by the pass rate on the attempts set aside, usually three per pair (Section~\ref{sec:matched}).

\begin{table}[t]
\begin{minipage}[t]{0.51\textwidth}\centering\footnotesize\setlength{\tabcolsep}{3pt}
\begin{tabular}{lcccc}
\toprule
Allocation & 134 & 214 & 267 & 356 \\
\midrule
Uniform, pair mean & 1.72$^{\dagger}$ & 1.16$^{\dagger}$ & 0.87$^{\dagger}$ & 0.55$^{\dagger}$ \\
Uniform, model estimate & 1.62$^{\dagger}$ & 1.12$^{\dagger}$ & 0.87$^{\dagger}$ & 0.55$^{\dagger}$ \\
Mixed pairs first & 1.78$^{\dagger}$ & 1.24$^{\dagger}$ & 0.99$^{\dagger}$ & 0.51$^{\dagger}$ \\
Binomial 2PL & 1.64$^{\dagger}$ & 0.95$^{\dagger}$ & 0.67$^{\dagger}$ & 0.24$^{\dagger}$ \\
\textbf{\method} & \textbf{1.36} & \textbf{0.81} & \textbf{0.54} & \textbf{0.20} \\
\bottomrule
\end{tabular}
\caption{\textbf{Score error at fixed run budgets on Terminal-Bench 2.0.} Columns give runs per test agent, including one pass over the 89 tasks. $\dagger$: significantly higher than \method\ (Table~\ref{tab:reruns_alloc}).}
\label{tab:reruns-fixed}
\end{minipage}\hfill
\begin{minipage}[t]{0.46\textwidth}\centering\footnotesize\setlength{\tabcolsep}{3pt}
\begin{tabular}{lcccc}
\toprule
& \multicolumn{2}{c}{$N$ runs} & \multicolumn{2}{c}{$2N$ runs} \\
\cmidrule(lr){2-3}\cmidrule(lr){4-5}
Release & Pass & \method & Pass & \method \\
\midrule
TB 2.0 & 2.76 & 2.28 & 2.13 & 2.13 \\
TB 2.1 & 2.64 & 2.38 & 2.11 & 2.11 \\
TB 4.0 & 3.41 & 3.30 & 2.69 & 2.69 \\
\bottomrule
\end{tabular}
\caption{\textbf{Prediction of an independent evaluation.} Error against three held-out attempts per pair, with runs drawn from the other two. At $2N$ runs both use every available attempt (Table~\ref{tab:matched}).}
\label{tab:independent-ref}
\end{minipage}
\end{table}

Before seeing the results we had specified how we would conduct the experiment and what we would count as a success. At 134, 178, 223, 267 and 356 runs we were to compare with uniform repetition scored by pair means. We required a significant gain on at least three occasions and a significant loss on none, using paired 95\% intervals over 30 splits. We also asked whether we could do as well in at most 214 runs as uniform allocation did in 267, saving at least 20\%, and required a significant advantage over allocation by binomial 2PL. We met all three requirements. Although we have printed the figures for 214 in Table~\ref{tab:reruns_alloc} in place of those for 223, the conclusion is the same if we put back the planned count.

To see what the choice of reruns buys, take 267 runs. Dividing evenly gives three attempts per task and an error of 0.0087. We obtained 0.0054. Here and in the next paragraph the unit is the whole score, i.e., 0.0054 means 0.54 percentage points. Over the five counts 134, 178, 214, 267 and 356 the reductions were 0.0033 to 0.0036 against uniform allocation scored by pair means, and 0.0026 to 0.0034 if we let the uniform allocation use our model as well. None of the paired intervals included zero.

We could in fact have stopped at 214 instead of 267, saving about a fifth. At 214 our error was 0.0081, giving a paired difference from 0.0087 of $-0.0006$ $[-0.0011,-0.0001]$. At 267 we were already below the uniform error at 356, though here the difference was inconclusive. Spending all 356 ourselves gave 0.0020 and a Kendall $\tau$ of 0.992 against the official order.

\paragraph{Stopping reruns at a tolerance.} To do without an advance specification of the budget we tried the following prescription on Terminal-Bench 2.0. After one pass make eight choices at a time by Equation~\ref{eq:voi}. At the end of a batch stop if 1.645 times the posterior standard deviation of the score is no greater than $\varepsilon$, going no further than 356 runs in any event. This is simply a normal 90\% half-width, with no replay calibration. Allowing three, two and one points gave 131, 183 and 266 runs respectively. The fractions within the allowance were 0.90, 0.89 and 0.84. To get as many agents within the same allowances took uniform rerunning 169, 249 and 356 runs.

Could we have got as much by changing the scoring alone? With the runs evenly distributed, changing the estimator helped only at 134 and 214, and then by at most 0.0009. Nor did it do to favour pairs on which we had seen both answers. This did worse than uniform allocation from 134 through 267, though a little better at 356 (0.51 against 0.55 points). The model we use to make the allocation matters too. With the binomial independence assumption the allocation was significantly worse than ours at all five counts.

We paid particular attention to agents less than 0.03 apart on the official scale. Of such pairs we got the order right for a fraction 0.855 at 267 runs, against 0.749 for uniform allocation. To put an interval on the score we drew ability, pair effects and the outstanding responses from the posterior predictive, keeping the fitted task parameters fixed. We took the fifth and 95th percentiles without further calibration. Observed coverage varied from 0.87 to 0.91, a little short of the intended 90\% at the larger counts.

All the figures in Tables~\ref{tab:main-reruns} and~\ref{tab:reruns_alloc} were obtained without checking the fit on the new agent. Suppose instead that we reserve half of each subsequent batch for uniform allocation if the first pass looks unlikely (Appendix~\ref{app:model-details}). With representative historical agents this changed the error by at most 0.022 points over seven budgets from 89 to 356, significantly only at 178. Reserving half for everybody would have cost 0.12 to 0.18 points at every count after the first pass.

When would it have been worth taking this precaution? Consider the fairly natural case in which we fitted on Terminal-Bench 2.0 and were then asked to evaluate agents on 2.1. Above 134 runs we should have done better at every budget simply to repeat the tasks uniformly. At 214 runs, for instance, we missed by 1.30 points against 1.15 for uniform repetition. With the check we missed by only 1.01. We subsequently tried the rule on 4.0, a release we had kept out of its design. We did significantly better than uniform repetition at 99 and 264 runs and nowhere significantly worse. Table~\ref{tab:gate} gives errors in percentage points for all four settings, with significant improvements over uniform repetition in bold.

The cutoff was the fifth percentile of a reference distribution obtained from the historical agents. There is no reason why exactly one agent in twenty in a fresh sample should fall below it. On 2.0, with both sets of agents from the same release, 8.5\% did so. On moving from 2.0 to 2.1 we found 56.7\% below it. This helps explain why we could afford the precaution within a release and still have it take effect so often on changing releases.

\begin{table}[t]
\centering\small
\begin{tabular}{llccc}
\toprule
Setting & Runs & Uniform reruns & Deciding reruns & With the check \\
\midrule
TB 2.0, same release & 134 & 1.79 & 1.34 & \textbf{1.34} \\
 & 214 & 1.17 & 0.79 & \textbf{0.80} \\
 & 356 & 0.56 & 0.21 & \textbf{0.22} \\
\midrule
TB 2.1, task parameters from TB 2.0 & 134 & 1.76 & 1.54 & \textbf{1.51} \\
 & 214 & 1.15 & 1.30 & \textbf{1.01} \\
 & 356 & 0.48 & 0.61 & \textbf{0.40} \\
\midrule
TB 2.1, same release & 134 & 1.58 & 1.49 & 1.43 \\
 & 214 & 0.99 & 1.17 & 1.14 \\
 & 356 & 0.47 & 0.43 & \textbf{0.38} \\
\midrule
TB 4.0, same release & 99 & 2.18 & 1.92 & \textbf{1.88} \\
 & 158 & 1.17 & 1.11 & 1.03 \\
 & 264 & 0.64 & 0.29 & \textbf{0.31} \\
\bottomrule
\end{tabular}
\caption{\textbf{Score error when the task parameters may not fit the test agents.} Errors are in percentage points. Bold marks an error significantly below uniform reruns. The Terminal-Bench 2.0 rows come from a separate replay with different attempt orders, so they differ slightly from Table~\ref{tab:reruns_alloc}.}
\label{tab:gate}
\end{table}

\begin{table*}[t]
\centering\small
\setlength{\tabcolsep}{4pt}
\begin{tabular}{lcccccc}
\toprule
Runs per test agent (official protocol: 445) & 89 & 134 & 178 & 214 & 267 & 356 \\
\midrule
Uniform reruns, pair mean & 2.12 & 1.72$^{\dagger}$ & 1.34$^{\dagger}$ & 1.16$^{\dagger}$ & 0.87$^{\dagger}$ & 0.55$^{\dagger}$ \\
Uniform reruns, model estimate & 2.05 & 1.62$^{\dagger}$ & 1.33$^{\dagger}$ & 1.12$^{\dagger}$ & 0.87$^{\dagger}$ & 0.55$^{\dagger}$ \\
Rerun mixed pairs first & 2.12 & 1.78$^{\dagger}$ & 1.49$^{\dagger}$ & 1.24$^{\dagger}$ & 0.99$^{\dagger}$ & 0.51$^{\dagger}$ \\
Binomial-2PL allocation & 2.17 & 1.64$^{\dagger}$ & 1.23$^{\dagger}$ & 0.95$^{\dagger}$ & 0.67$^{\dagger}$ & 0.24$^{\dagger}$ \\
\textbf{Ours} & \textbf{2.05} & \textbf{1.36} & \textbf{1.01} & \textbf{0.81} & \textbf{0.54} & \textbf{0.20} \\
\midrule
Kendall $\tau$, ours / uniform & 0.927 / 0.928 & 0.951 / 0.939 & 0.965 / 0.955 & 0.972 / 0.959 & 0.979 / 0.967 & 0.992 / 0.980 \\
Close pairs ordered, ours / uniform & 0.64 / 0.59 & 0.69 / 0.64 & 0.76 / 0.68 & 0.81 / 0.72 & 0.86 / 0.75 & 0.95 / 0.84 \\
Coverage of our 90\% interval & 0.91 & 0.91 & 0.89 & 0.88 & 0.87 & 0.88 \\
\bottomrule
\end{tabular}
\caption{\textbf{Deciding reruns on Terminal-Bench 2.0.} The upper block gives the mean absolute error of the official score, $\times100$, over 30 splits. $^{\dagger}$ marks an error significantly above ours.}
\label{tab:reruns_alloc}
\end{table*}

\subsubsection{Toolathlon: rerun allocation and costs on an additional benchmark}
\label{sec:toolathlon}

We had made our choices concerning task parameters, priors, batch size and allocation on Terminal-Bench and left them unchanged for Toolathlon~\citep{li2025toolathlon}. Here we had 22 models, each with three attempts at 108 tasks, or 324 executions for a full evaluation. In taking the mean pass rate for reference we counted a run as unsuccessful unless we had a true verdict, including failures to record a verdict. We made 30 divisions, putting aside six models and fitting on the other 16 each time.

\paragraph{Rerun allocation.} To make the comparison as close as possible we fixed the order in which the three responses of any pair would be seen. Both procedures saw the first on all 108 tasks and both scored by Equation~\ref{eq:repeat-irt}. All that remained to vary was whether to distribute the extra attempts evenly or by expected reduction in variance. The four paired 95\% bootstrap intervals over splits at equal budgets all favoured the latter (Table~\ref{tab:main-toolathlon-reruns}). With 216 runs we missed by 0.5496 points on average. With uniform allocation and 270 runs the figure was 0.5635. We thus saved 20\% for much the same observed error. The interval for the difference, $[-0.0872,0.0600]$ points, does not establish equivalence.
\begin{table}[t]
\centering\footnotesize
\setlength{\tabcolsep}{5pt}
\begin{tabular}{rrr}
\toprule
Total executions & Uniform rerun allocation & \method\ allocation \\
\midrule
162 & 1.35 & \textbf{0.93} \\
216 & 0.88 & \textbf{0.55} \\
259 & 0.64 & \textbf{0.22} \\
270 & 0.56 & \textbf{0.13} \\
\bottomrule
\end{tabular}
\caption{\textbf{Adaptive reruns on Toolathlon.} Score MAE in percentage points (lower is better), averaged over 30 splits. Budgets include the first run on every one of the 108 tasks.}
\label{tab:main-toolathlon-reruns}
\end{table}

\paragraph{Estimated dollar costs.} Of the 22 models we could price only 14. In six cases at least one task lacked a usable \texttt{agent\_cost.total\_cost} in the trajectories. Two more gave zero throughout. We never put in a zero for a missing price. For each remaining model we took the mean of the available costs for each task and multiplied by the number of attempts we had assigned it, counting the initial 108 runs. We summed these products only after allocating the runs, so that a low price could play no part in the selection.

How we average matters a little here. In the same 30 splits we had 111 occasions on which one of these 14 models appeared in the test set. We first averaged over such occasions for each model and gave each model equal weight. In going from 270 uniform runs to 216 adaptive runs we would have saved 25.4\% on average, with respective MAEs of 0.57 and 0.55 points. Against all 324 runs the saving would have been 38.1\%. Had we added up the costs before taking ratios we should have obtained 24.9\% and 37.7\%. The dollar amounts in Table~\ref{tab:toolathlon-cost} are means estimated from recorded task prices. We incurred no fresh charges and the calculation leaves the errors in the original replay unchanged.
\begin{table}[t]
\centering\footnotesize
\setlength{\tabcolsep}{5pt}
\begin{tabular}{lrrr}
\toprule
Procedure & Total executions & MAE & Estimated USD \\
\midrule
\method & 216 & 0.55 & 367.04 \\
Uniform reruns & 270 & 0.57 & 488.50 \\
Full evaluation & 324 & 0.00 & 589.05 \\
\bottomrule
\end{tabular}
\caption{\textbf{Toolathlon cost estimates on 14 models.} Each allocated attempt is charged its agent--task mean recorded cost. Full evaluation defines the reference score and therefore has zero error against it.}
\label{tab:toolathlon-cost}
\end{table}

\paragraph{Stopping and fixed budgets.} In reading the Toolathlon entries in Tables~\ref{tab:stop} and~\ref{tab:operating}, allow three attempts for every task charged. We took the majority verdict for each model on each task, with one exception. For the random subset in Table~\ref{tab:operating} we averaged the selected tasks' pass rates, each based on all three trials. There are only six test agents on any one of the same 30 splits, so one agent changes a proportion by a sixth. With 49 tasks on average we came within four points for 94\% of the agents. At three and two points we obtained 92\% and 78\% coverage respectively. All three fall short of the intended 95\%. With \atlas, 47\% of the agents exhausted the tasks before reaching its threshold.

\subsubsection{One run budget for task selection and reruns}
\label{sec:joint-budget}

There is nothing in the variance calculation that obliges us to try a task even once. We therefore allowed the procedure to spend its entire allowance as it pleased, leaving the divisions, responses and quantity to be estimated unchanged. At each step we applied Section~\ref{sec:rerun} also to the pairs for which we had no observation, taking those with the largest expected reduction in variance. We retained the observed answers and supplied predictions from Equation~\ref{eq:repeat-irt} for the remainder.

To isolate the effect of permission to repeat a task, compare the two \method\ rows of Table~\ref{tab:joint-budget} in Section~\ref{sec:main-reruns}. In the row \emph{without reruns} a task becomes ineligible once tried. The model used for scoring is the same in both rows. A comparison with \emph{uniform passes} changes the estimator as well. There we take successive passes in random order and report the observed mean, so an allowance of $N$ buys exactly one pass. All three aim at the average over the full record.

At what point did we gain by being free to go back? Up to half a pass there was little occasion to do so and we could detect no significant difference between the two versions of \method. From one pass onwards we gained significantly on both benchmarks. Against uniform passes the advantage of allowing repeats was significant throughout on both tests, with zero outside every paired 95\% interval. We can even give the uniform procedure a head start. On Terminal-Bench 2.0 we obtained 1.87 points in 67 runs against 2.18 for all 89 runs of an ordinary pass. On Toolathlon we obtained 1.56 in 81 runs against 1.78 in 108. Only the former difference reached significance.

There is some overlap here between the observations we use and those by which we judge the prediction. In Appendix~\ref{sec:matched} we remove the overlap on Terminal-Bench and include two releases with little history, on which we gain less.

\subsection{Score prediction at all budgets}
\label{app:score-full}

For comparison with the fifth of the tasks used in Table~\ref{tab:main20} of the main text we give here the figures for a tenth for every method (Table~\ref{tab:main}). To follow any one method over all five allowances see Table~\ref{tab:score_full}. We have printed even the counts below four there, though we left them out of the primary family of comparisons in Appendix~\ref{sec:baselines}.

\begin{table}[t]
\centering\footnotesize
\setlength{\tabcolsep}{4pt}
\begin{tabular}{lcccccccc}
\toprule
& \multicolumn{2}{c}{Verified (50)} & \multicolumn{2}{c}{Lite (30)} & \multicolumn{2}{c}{CORE (4)} & \multicolumn{2}{c}{$\tau$-bench (5)} \\
\cmidrule(lr){2-3}\cmidrule(lr){4-5}\cmidrule(lr){6-7}\cmidrule(lr){8-9}
Method & MAE & $\tau$ & MAE & $\tau$ & MAE & $\tau$ & MAE & $\tau$ \\
\midrule
tinyBenchmarks & 3.97$^{\dagger}$ & 0.865$^{\dagger}$ & 4.66$^{\dagger}$ & 0.782$^{\dagger}$ & 14.38$^{\dagger}$ & 0.465$^{\dagger}$ & 15.43$^{\dagger}$ & 0.312$^{\dagger}$ \\
CTT subset & 3.27$^{\dagger}$ & 0.889$^{\dagger}$ & 3.96$^{\dagger}$ & 0.820$^{\dagger}$ & 7.88$^{\dagger}$ & 0.544$^{\dagger}$ & 8.00 & 0.465 \\
Mid-range static subset & 4.49$^{\dagger}$ & 0.882$^{\dagger}$ & 3.44$^{\dagger}$ & 0.850 & 8.46$^{\dagger}$ & 0.565$^{\dagger}$ & 8.17 & 0.513 \\
\ptairt & 3.08$^{\dagger}$ & 0.876$^{\dagger}$ & 3.90$^{\dagger}$ & 0.794$^{\dagger}$ & 11.89$^{\dagger}$ & 0.559$^{\dagger}$ & 7.80 & \textbf{0.527} \\
\fluid & 2.47$^{\dagger}$ & 0.897 & 2.83$^{\dagger}$ & \textbf{0.857} & 8.81$^{\dagger}$ & 0.587$^{\dagger}$ & 8.25$^{\dagger}$ & 0.458$^{\dagger}$ \\
\atlas & 2.56$^{\dagger}$ & 0.895$^{\dagger}$ & 3.06$^{\dagger}$ & 0.845 & 7.55 & \textbf{0.651} & 9.01$^{\dagger}$ & 0.490 \\
\textbf{\method} & \textbf{2.34} & \textbf{0.902} & \textbf{2.38} & 0.855 & \textbf{6.91} & 0.649 & \textbf{7.58} & 0.509 \\
\bottomrule
\end{tabular}
\caption{\textbf{Score error and ranking quality at a tenth of the benchmark.} Marks as in Table~\ref{tab:main20}.}
\label{tab:main}
\end{table}

\begin{table}[t]
\centering\small
\begin{tabular}{llccc}
\toprule
Benchmark & Tasks run & Ours & \atlas & Random \\
\midrule
Verified & 25 & 2.97 & 3.27$^{\dagger}$ & 7.77$^{\dagger}$ \\
 & 50 & 2.34 & 2.56$^{\dagger}$ & 5.65$^{\dagger}$ \\
 & 100 & 1.77 & 2.00$^{\dagger}$ & 3.37$^{\dagger}$ \\
 & 150 & 1.43 & 1.59$^{\dagger}$ & 2.41$^{\dagger}$ \\
 & 250 & 0.84 & 1.07$^{\dagger}$ & 1.76$^{\dagger}$ \\
\midrule
Lite & 15 & 3.42 & 3.96$^{\dagger}$ & 7.93$^{\dagger}$ \\
 & 30 & 2.38 & 3.06$^{\dagger}$ & 5.82$^{\dagger}$ \\
 & 60 & 1.56 & 2.23$^{\dagger}$ & 4.46$^{\dagger}$ \\
 & 90 & 1.11 & 1.71$^{\dagger}$ & 3.59$^{\dagger}$ \\
 & 150 & 0.67 & 1.16$^{\dagger}$ & 2.29$^{\dagger}$ \\
\midrule
CORE & 2 (below floor) & 8.84 & 10.33 & 22.86 \\
 & 4 & 6.91 & 7.55 & 15.57$^{\dagger}$ \\
 & 9 & 5.09 & 5.43 & 9.08$^{\dagger}$ \\
 & 14 & 3.56 & 4.39$^{\dagger}$ & 6.57$^{\dagger}$ \\
 & 22 & 2.29 & 3.10$^{\dagger}$ & 4.42$^{\dagger}$ \\
\midrule
$\tau$-bench & 2 (below floor) & 9.76 & 10.51 & 28.49 \\
 & 5 & 7.58 & 9.01$^{\dagger}$ & 15.14$^{\dagger}$ \\
 & 10 & 6.13 & 7.91$^{\dagger}$ & 10.30$^{\dagger}$ \\
 & 15 & 4.86 & 7.27$^{\dagger}$ & 8.41$^{\dagger}$ \\
 & 25 & 3.28 & 5.56$^{\dagger}$ & 5.68$^{\dagger}$ \\
\bottomrule
\end{tabular}
\caption{\textbf{Error of the predicted full-benchmark pass rate at five budgets.} Errors are mean absolute errors in percentage points over 30 splits. The budgets are 5\%, 10\%, 20\%, 30\% and 50\% of the benchmark. \atlas\ is its p-IRT estimator. Its fit failed on 2 of the 30 $\tau$-bench splits, so its $\tau$-bench entries average 28 splits, and the paired tests use the same 28. $^{\dagger}$: significantly worse than ours after Holm correction over the 36 comparisons at budgets of at least four tasks. Rows marked below floor are not tested.}
\label{tab:score_full}
\end{table}

\subsection{Additional operating-point notes}
\label{app:operating-points}

\paragraph{Construction of the group-budget rule.} Let $\mathcal C$ be the historical agents and $V$ the variance of their fitted abilities. We replay the adaptive test on them and set
$v(K)=|\mathcal C|^{-1}\sum_{i\in\mathcal C}\bigl(\sum_{j\in Q_{i,K}}I_j(\hat\theta_{i,j})\bigr)^{-1}$, where $Q_{i,K}$ holds the first $K$ tasks selected for agent $i$ and $\hat\theta_{i,j}$ is its posterior mean just before task $j$. The offset is $d=\tau_{\mathrm{rep}}(N)-\tfrac{2}{\pi}\arcsin\sqrt{V/(V+v(N))}$. Here $\tau_{\mathrm{rep}}(N)$ is the Kendall $\tau$ of the replayed historical agents after all $N$ tasks. For the margin, we split the historical agents 30 times. Each internal test set has $\max(6,\min(n_{\mathrm{new}},\lfloor|\mathcal C|/3\rfloor))$ agents, where $n_{\mathrm{new}}$ is the size of the new group. On each split, we refit the model and $d$ on the other historical agents. We record $\widehat\tau(K)$ minus the $\tau$ measured on the internal test set. $m_q(K)$ is the $q$-quantile of these 30 values, with linear interpolation. If no $K\le N$ satisfies Equation~\ref{eq:main-certificate}, the rule returns the whole benchmark. The test agents are ranked by their posterior mean ability under this fit.

Notice how little we have to go on at the upper end. For any $q$ above 0.97 we are merely interpolating between the two largest of 30 observations. We cannot specify as small a miss rate as we please on this evidence. By the time we see the first new agent we have already settled both the margin and the budget.

\rev{\paragraph{How many tasks an oracle needs.}
\label{app:oracle-bound}
How much sooner might we have stopped on a small benchmark had we known the agent's ability to begin with? Give an oracle, free of charge, the posterior mean of $\theta_i$ computed from all the agent's answers. Leave it the task parameters we fitted on the historical agents. It can now spend its $m$ observations on the largest values of $p_{ij}(1-p_{ij})$, allowing the predicted probability for each task left over.}

There is no need to simulate the answers. Under the fit, the number of passes among the remaining tasks has a Poisson-binomial distribution. Subtract its mean from this count and divide by $N$ to obtain the error. For any proposed $m$ we have only to sum the probabilities of counts within $N\varepsilon$ of the mean to find the chance of coming within tolerance.

\rev{Table~\ref{tab:oracle_bound} uses the same 30 splits, test agents and calibration fits as Table~\ref{tab:stop}. Its columns are as follows.}
\begin{itemize}[leftmargin=*]
    \item \rev{\emph{oracle} is the smallest $m$ at which the expected share of test agents within $\varepsilon$ reaches 0.95.}
    \item \rev{\emph{\method} is the mean stopping count of Table~\ref{tab:stop}.}
    \item \rev{met$_{\text{o}}$ is the oracle's expected share at \method's count.}
\end{itemize}

Even with this considerable advantage the oracle must still do 25, 30 and 34 of the 45 tasks on CORE-bench Hard at four, three and two points respectively. We did 30, 33 and 38. On $\tau$-bench airline the corresponding counts out of 50 are 36, 40 and 44 for the oracle and 41, 44 and 45 for us.

On the larger tests we get the rather curious answer that at four points the oracle need do nothing at all. With 300 or 500 tasks the Bernoulli variation alone is small enough on averaging. On this model we may therefore charge the entire count in Table~\ref{tab:stop} at four points to finding out $\theta_i$. At two points even the oracle needs about a hundred tasks.

How well do the calculations stand up to replay? At our stopping count the entries under met$_{\text{o}}$ range from 0.97 to 1.00. The corresponding observed fractions for the oracle on these random splits, omitted from the table, range from 0.94 to 1.00. Everything in the calculation depends on the fitted probabilities. A poor fit or a change in the population could mislead us, and we have no lower bound here applicable to estimators in general.

\begin{table}[t]
\centering\footnotesize
\setlength{\tabcolsep}{5pt}
\begin{tabular}{lrrrrrrrrr}
\toprule
& \multicolumn{3}{c}{$\varepsilon = 4$ points} & \multicolumn{3}{c}{$\varepsilon = 3$ points} & \multicolumn{3}{c}{$\varepsilon = 2$ points} \\
\cmidrule(lr){2-4}\cmidrule(lr){5-7}\cmidrule(lr){8-10}
Benchmark (tasks) & oracle & \method & met$_{\text{o}}$ & oracle & \method & met$_{\text{o}}$ & oracle & \method & met$_{\text{o}}$ \\
\midrule
Verified (500) & 0 & 112 & 1.00 & 0 & 170 & 1.00 & 108 & 191 & 0.99 \\
Lite (300) & 0 & 63 & 1.00 & 41 & 105 & 0.99 & 103 & 148 & 0.99 \\
CORE (45) & 25 & 30 & 0.97 & 30 & 33 & 0.97 & 34 & 38 & 0.97 \\
$\tau$-bench (50) & 36 & 41 & 0.99 & 40 & 44 & 0.99 & 44 & 45 & 0.99 \\
\bottomrule
\end{tabular}
\caption{\textbf{How many tasks an oracle needs.} The oracle knows each agent's ability and predicts the unrun tasks from the fitted task parameters.}
\label{tab:oracle_bound}
\end{table}

\section{Component Studies}
\label{app:component-details}
There are several points in the construction of the test at which we had a choice. We describe here what happened when we went back and made a different choice. We also consider how we should reckon the cost of the test and what answers we should allow ourselves to see in judging it.
\subsection{The task parameters explain most of the gain}
\label{sec:why-differ}

Take the case of $\tau$-bench. At a fifth of the tasks we could lose 0.101 in Kendall's $\tau$ merely by taking the task parameters from \fluid. Had we taken its maximum a posteriori (MAP) estimate of ability instead, the most we could have lost on \emph{any} of the tests was 0.006.

Here is how we made the substitutions in Table~\ref{tab:attrib}. Read down a column, keeping to the test and the number of tasks at its head. For the first entry we ran our own procedure with $\lambda$ held at 10 and ordered the agents by their posterior means of ability. Allow for a difference of as much as 0.025 on looking up this entry in Tables~\ref{tab:main20} and~\ref{tab:main}. For each subsequent entry we went to the published program for the part we wanted, fitted it on our own division of the agents and ran the test again. We continued to rank by ability throughout. We give the change from the first entry averaged over the same 30 divisions, with a dagger where the loss was significant.

There is a useful check on this arithmetic. If we take \emph{both} the task parameters and the ability estimator from \fluid, we ought to get back the result of the authors' adaptive script. We did, to within 0.004 in mean $\tau$ in all ten cases, provided of course that we compared ranks by ability. In Tables~\ref{tab:main20} and~\ref{tab:main} we had used the score predicted by \fluid.

The loss of 0.101 quoted above was unusually large. The corresponding losses were 0.012 at a fifth of Terminal-Bench 2.0 and 0.056 at a tenth of CORE-bench. Even so, where we had an advantage over \fluid, replacing the task parameters generally sufficed to account for most of it. With the parameters of \atlas\ we gave up between 0.012 and 0.083. We also tried allowing a lottery among the five most informative tasks, the randomesque choice in \atlas. Apart from a loss of 0.047 at a tenth of CORE-bench it made little difference.

\begin{table*}[t]
\centering\small
\setlength{\tabcolsep}{4pt}
\begin{tabular}{lcccccccccc}
\toprule
Swapped into our method & TB 2.0 9 & TB 2.0 18 & Verified 50 & Verified 100 & Lite 30 & Lite 60 & CORE 4 & CORE 9 & $\tau$-bench 5 & $\tau$-bench 10 \\
\midrule
Ours ($\tau$) & 0.858 & 0.909 & 0.899 & 0.925 & 0.870 & 0.910 & 0.660 & 0.775 & 0.484 & 0.617 \\ \midrule
\fluid's task parameters & $+0.003$ & $-0.012$$^{\dagger}$ & $-0.004$$^{\dagger}$ & $-0.011$$^{\dagger}$ & $-0.014$$^{\dagger}$ & $-0.019$$^{\dagger}$ & $-0.056$$^{\dagger}$ & $-0.016$ & $-0.031$ & $-0.101$$^{\dagger}$ \\
\atlas's 3PL parameters & $-0.012$$^{\dagger}$ & $-0.021$$^{\dagger}$ & $-0.016$$^{\dagger}$ & $-0.018$$^{\dagger}$ & $-0.039$$^{\dagger}$ & $-0.036$$^{\dagger}$ & $-0.050$$^{\dagger}$ & $-0.045$$^{\dagger}$ & $-0.019$ & $-0.083$$^{\dagger}$ \\
\fluid's MAP estimator & $+0.001$ & $-0.002$ & $+0.001$ & $-0.000$ & $-0.001$ & $-0.002$ & $-0.002$ & $+0.001$ & $+0.004$ & $-0.006$ \\
\atlas's randomesque selection & $+0.004$ & $-0.006$ & $+0.001$ & $-0.001$ & $-0.006$ & $-0.000$ & $-0.047$$^{\dagger}$ & $-0.001$ & $+0.026$ & $+0.008$ \\
\fluid's parameters and estimator & $-0.000$ & $-0.016$$^{\dagger}$ & $-0.004$ & $-0.012$$^{\dagger}$ & $-0.017$$^{\dagger}$ & $-0.021$$^{\dagger}$ & $-0.071$$^{\dagger}$ & $-0.022$ & $-0.033$ & $-0.105$$^{\dagger}$ \\
\bottomrule
\end{tabular}
\caption{\textbf{Which component makes the difference.} One component of our method is replaced by the one a baseline uses, fitted on the same split. The first row uses a fixed $\lambda=10$ and ranks by posterior mean ability. Rows after the first give the change in Kendall $\tau$. \atlas's rows on $\tau$-bench average the 28 splits on which its fit succeeded.}
\label{tab:attrib}
\end{table*}

Before attributing the loss to calibration we have to dispose of a fairly obvious objection. In taking over the parameters of \atlas\ we acquire a third parameter per task. Might we have done just as well with three ourselves? We went a step further and allowed four. To give the 2PL, 3PL and 4PL a fair trial we used one estimator, one rule for choosing tasks and the same penalty on the discriminations throughout. We pulled the lower asymptote (guessing) towards zero and the upper towards one. Unless the answers supplied evidence to the contrary a task would thus remain at the boundary. On some tests as few as 1 and on others as many as 21 tasks moved off it, most of them on SWE-bench Verified.

We looked first at very short tests, trying every length from 4 to 9 tasks, and then at a tenth and a fifth of each of the five benchmarks. On the three largest the agreement in both ranking quality and score error extended to the third decimal place. Even the largest difference we could find on any of the five was only 0.011. Two parameters will evidently do for the comparisons we are making here. There is rather more to be said about their estimation.

To see the difficulty, imagine sorting 35 agents by ability and going down a column of answers. Somewhere in the matrix we may well come upon a task which divides the list almost neatly into two, if only by accident. We shall give it a large discrimination. Now the very accident which made us overrate the task makes it particularly likely to be chosen by maximum information. Our next 35 agents are unlikely to oblige us with so neat a division.

This effect has long been known in adaptive testing as capitalization on calibration error \citep{vanderlinden2000capitalization}. With a great many examinees it need trouble us little. For comparison, \fluid\ had 102 language models and \atlas\ had thousands. We had between 35 and 130 historical agents. What this can mean in practice is perhaps best seen on $\tau$-bench airline, where we had just 35. As far down as the 95th percentile we found a discrimination of 55.3 for the three-parameter fit of \atlas, 2.72 for \fluid\ and 1.23 for our fit. In the same order we obtained 33.3, 3.12 and 1.81 over the first ten splits of Terminal-Bench 2.0. We believe that much of what we gained over the other IRT methods came from pulling these exceptional estimates back towards $a_j=1$.

It would be tempting to settle on $\lambda=10$ throughout. On SWE-bench Verified, however, where we have most agents to draw on, this would leave us with a larger expected calibration error than \fluid. At the expense of three more fits per split we can let the historical agents themselves determine the penalty by internal validation over a grid (Table~\ref{tab:lambda}). On Verified all 30 splits gave 1, whereas with fewer agents we obtained values across the grid. On Verified we now had a calibration error of 0.010 to \fluid's 0.012 and at 50 tasks reduced the score error from 2.55 to 2.28 points. We lost a little in one comparison, $\tau$ at 100 tasks falling from 0.925 to 0.922.

If our account is correct, would a second set of agents give us much the same discriminations as the first? We divided the historical agents at random into halves within each split and fitted each half separately without a penalty. For difficulty we obtained correlations of 0.89, 0.82, 0.79, 0.75 and 0.27 on the five design benchmarks. In the same order the correlations for discrimination were only 0.66, 0.32, 0.22, 0.50 and 0.20. Agreement tended to deteriorate with fewer agents, each half having only 17 to 47. By taking subsamples on SWE-bench Verified we could ask a further question. Where the two halves agreed better, could we afford a lighter penalty? At a tenth of the tasks we could (Spearman $-0.54$). At half the tasks the association actually ran the other way ($+0.38$). The relation thus appears at budgets which still leave considerable scope for selection.

\subsection{Repeated attempts must be modelled, and reruns allocated per agent}
\label{sec:c7}

On the first two attempts alone one can see why we were reluctant to count five attempts as five independent observations. Pick out the occasions on which the first attempt succeeded. On what fraction of these did the second succeed also? We get 0.827 from the records. Had we used the binomial calculation we should have put the fraction at 0.752 and attached too much value to trying again. Allowing each agent its own departure on each task brought the prediction up to 0.818. This improvement extended to prediction of the attempts we had put aside on all 30 splits. We obtained $-0.318$ in log likelihood per run where previously we had $-0.363$, and 0.045 on the Brier scale where we had 0.056.

How far need we go in allowing for this dependence? We tried an economy which would be difficult to justify if our interest lay in the very next attempt. Having estimated a scale $\sigma_j$ for each task we discarded the separate estimates and used their average for every task. We had some grounds for doubting the estimates individually. On dividing the historical agents in two the agreement between halves was about as poor as for discrimination and much poorer than for difficulty (correlations 0.50, 0.50 and 0.38 on the three releases).

For an individual prediction we did indeed lose significantly by this economy, 0.0016 in log likelihood per run and 0.0009 in Brier score. Yet try as we might to distinguish the two sets of score errors, at 89, 134, 178, 214, 223, 267 or 356 runs, we found no significant difference. For deciding how much we stand to gain by another run it seems especially important to allow for an agent--task effect at all. The finer distinctions between tasks appear chiefly in forecasting individual outcomes.

Next consider an agent for whom we have gone round the tasks evenly. Without asking for a single fresh run we can score the record twice, once by averaging the attempts and again by taking our posterior estimate. This bought us from 0.00 to 0.09 percentage points. To do the next comparison we must go back to the beginning of the replay, since we now want to spend the same allowance differently. Keeping the posterior estimate we gained a further 0.26 to 0.34 points. Of the total gain beyond one pass we can therefore put 74\% to 100\% down to whom we asked to repeat what. At a pass exactly we have the census point encountered earlier and neither change helped.

A benchmark designer might reasonably prefer to settle the matter once, specifying beside each task how often everyone is to try it. We could do this with our estimates of scale. It was, however, only at 134 runs that we got anything appreciable for our trouble, an error of 1.70 points where equal counts gave 1.86. At 178, 267 and 356 runs we might as well have gone round evenly. The saving of about one run in five over uniform repetition in Table~\ref{tab:reruns_alloc} came when we allowed ourselves to make out a different schedule for each agent as its answers came in.

We would hesitate to use even this last arrangement without some means of finding out whether the answers were at all like those on which we had fitted the model. When we took the task parameters from a different release we should actually have been better off going round evenly. We recovered the advantage by the following compromise (Table~\ref{tab:gate}). If the first set of answers from an agent was unlikely under the fit, we set aside half of every further batch for that agent and distributed those runs evenly.

\subsection{The same comparison under a matched reference}
\label{sec:matched}

A peculiarity of scoring against the full record is that the more of it we buy the more of the answer we have in hand. At the extreme we shall predict perfectly even if the agent would do quite differently tomorrow. We should have liked to put the agent through the whole examination afresh. On Terminal-Bench we can come fairly close to doing this with the records we have.

For each split we shuffled the attempts within each combination of agent and task and drew a line after the second attempt. To the left of the line are the only observations any of us may ask for. To the right are the observations from which we compute the pass rate we are all trying to predict. We call the latter rate the matched reference. On 2.1 and 4.0 there are invariably three of the five attempts to the right. On 2.0 this is true of 94.8\% of the pairs. For the rest we have anything from one to eight there, enough to keep every agent and every task. The two records have no attempt in common. In particular we can now take one attempt on each task in the ordinary way, charge $N$ runs to the same pool and judge the result by the very same independent evaluation (Table~\ref{tab:matched}).

\begin{table}[t]
\centering\small
\begin{tabular}{llrrrrrr}
\toprule
Release & Runs spent & $0.25N$ & $0.50N$ & $0.75N$ & $1.00N$ & $1.50N$ & $2.00N$ \\
\midrule
TB 2.0 & one or two complete passes & 7.30 & 5.00 & 3.59 & 2.76 & 2.50 & 2.13 \\
 & our selection, one run & 3.82 & 2.97 & 2.71 & 2.70 & 2.70 & 2.70 \\
 & our selection and reruns & \textbf{3.82} & \textbf{2.89} & \textbf{2.51} & \textbf{2.28} & \textbf{2.14} & \textbf{2.13} \\
\midrule
TB 2.1 & one or two complete passes & 6.92 & 4.37 & 3.54 & 2.64 & 2.30 & 2.11 \\
 & our selection, one run & 3.85 & 2.96 & 2.58 & 2.60 & 2.60 & 2.60 \\
 & our selection and reruns & \textbf{3.85} & \textbf{2.94} & 2.75 & \textbf{2.38} & \textbf{2.17} & \textbf{2.11} \\
\midrule
TB 4.0 & one or two complete passes & 8.11 & 5.54 & 3.84 & 3.41 & 3.35 & 2.69 \\
 & our selection, one run & 4.79 & 3.73 & 3.35 & 3.23 & 3.23 & 3.23 \\
 & our selection and reruns & 4.79 & 3.92 & 3.59 & 3.30 & \textbf{2.79} & \textbf{2.69} \\

\bottomrule
\end{tabular}
\caption{\textbf{A matched reference.} The recorded attempts of each agent--task pair are split into two for acquisition and the rest, three for most pairs, for reference. Error of the predicted benchmark score in points, 30 splits.}
\label{tab:matched}
\end{table}

It makes quite a difference which release we take. On 2.0, with 95 agents to learn from, we had got ahead of an ordinary pass by the time we had spent three quarters of its cost. The difference of $-0.25$ points was significant. At the price of a pass the difference was $-0.48$ and at twice the price $-0.63$. In the last comparison we are still asking what we have gained over going round \emph{once}. Allow the ordinary procedure to go round twice and we both obtain 2.13 points, as indeed we must since we have both seen everything to the left of the line (Table~\ref{tab:independent-ref}).

On the other two releases there are far fewer agents to learn from. At $1.00N$ our differences from an ordinary pass were $-0.26$ percentage points on 2.1 and $-0.11$ on 4.0. We could establish neither advantage. We had to go as far as $1.50N$ before we could do so, gaining between 0.47 and 0.72 points at $1.50N$ and $2.00N$. At the other end of the scale, below half a pass, we fell short of an ordinary pass everywhere by 1.1 to 1.4 points. We had come upon much the same limit in varying the run budget earlier.

Suppose, however, that we can afford only a quarter of a pass whichever method we use. Our errors of 3.85 and 4.79 points then compare with 6.92 and 8.11 for the first quarter in protocol order. There is considerable value in selection here even though we cannot dispense with the qualification on beating a whole pass. With disjoint records we need at least three quarters of a pass on 2.0 and a pass and a half on the other two releases.

It would be rash to infer from three releases how many agents we need. Along with the number of agents we have changed their identities and the tasks themselves. We can, however, keep the 32 agents under test and every task on 2.0 fixed and thin out the history. We drew 30 samples apiece of 9, 13, 17, 30 and 95 historical agents. For this exercise we returned to scoring against the full record. At the price of one pass our difference from taking the tasks in protocol order went steadily down, from $+0.15$ and $+0.04$ points, neither significant, to $-0.16$, $-0.43$ and $-0.58$, all significant.

For comparison we have 9 agents per split on 3.0, 13 on 4.0 and 16 on 2.1. By keeping only nine or thirteen on 2.0 we can reproduce the first two results. With seventeen, though, we still win significantly on 2.0, whereas with sixteen on 2.1 we do not. The shortage of agents would thus account for the result on 4.0 but seems at best a partial explanation for 2.1. If we stop short of a pass and give the protocol only as many runs as we take ourselves, we gain at every pool size, by 1.18 to 2.31 points.

\subsection{Per-task evaluation cost}
\label{app:costs}

If we can dispense with four tasks in five, can we also dispense with four dollars in five?

For 35 submissions to SWE-bench Verified we can look up the actual price of a task in the released trajectory (\texttt{instance\_cost}). All 35 used mini-SWE-agent, a restriction we return to below. The median was \$0.224 but the mean was \$0.366, with a 90th percentile of \$0.859 and a maximum of \$3.29. There is good reason to expect the price to depend on our choice of tasks. A failure cost 1.38 times as much as a success and the correlation of price with difficulty was 0.521.

Some care is needed in counting the submissions on Terminal-Bench 2.0. We found step-by-step token counts for nine submissions from seven scaffolds, three submissions falling outside our 127 agents. For Table~\ref{tab:cost_general} we could make do with totals per run. Requiring these on at least 90\% of the tasks gave us ten of our agents from four scaffolds. Taking the ratio of tokens spent on a failure to those spent on a success within each submission, we obtained a median ratio of 1.91.

\paragraph{What the stopping rule saves in dollars.} We went back to each split on Verified and replayed the rule with that split's fit for whichever of the 35 priced submissions fell in the test set. This gave 259 occasions on which we could charge an agent exactly what it had paid for the tasks we chose.

At four points we would have paid \$42.70 of the \$195.10 for a complete evaluation, saving about \$152 per agent. We spent 21.9\% of the money on 18.0\% of the tasks. The difference is worth allowing for since we tended to buy the dearer runs. Moreover these particular agents took only 90 tasks on average against 112 for test agents generally. Tightening the tolerance to three points brought the share of tasks to 32.3\% and that of the bill to 39.9\%. At two points the corresponding shares were 38.9\% and 48.9\%.

We can thus put a price on the saving for this family of scaffolds at its recorded rates, though we cannot guarantee a saving in dollars.

\paragraph{Other cost structures.} How much of this result might we owe to mini-SWE-agent? We looked for every other source in our data from which we could price individual runs for at least seven agents. For each we went through the stopping calculation again at four points. To vary prices without having to change agents at all we also tried assigning hypothetical prices to every run of every test agent (Table~\ref{tab:cost_general}).

In part (a), for the recorded prices, compare the fraction of the original bill we paid with the fraction of tasks we ran. We give both fractions and their ratio. In part (b) we can make the two fractions agree by charging the same for every run. We then tried charging in proportion to difficulty, or making a failure cost 1.38 or 1.91 times a success as suggested by the two sets of observations above. We also tried charging extra for uncertainty, drawing task prices from a heavy-tailed distribution and combining all these features.

On four sources we could dispense with at least a fifth of the tasks. In each of the four we spent a disproportionate share of the money, between 1.08 and 1.22 times the share of tasks. We tend to learn most from the tasks that give an agent trouble and these tend to be expensive. Verified seems quite ordinary in this respect. Changing our hypothetical prices altered the size of the saving considerably without once changing the order of the benchmarks. We would have paid 18 to 29\% on Verified and 11 to 28\% on Lite, but 45 to 86\% on the three small tests where we did most of the work anyway.

Consider in particular the 22 agents on Terminal-Bench 2.1. Once we have put aside the test agents we have just 16 left, uncomfortably close to the minimum of 12 in Appendix~\ref{sec:results-compress}. We ran 96\% of the tasks. There is little scope here for economy however we reckon it, about 4\% in tasks and 5\% in money. We would expect substantial savings in dollars only where we can first dispense with a substantial part of the work.

\begin{table}[t]
\centering\footnotesize
\setlength{\tabcolsep}{4pt}
\begin{tabular}{llrrcrr}
\toprule
\multicolumn{7}{l}{\emph{(a) Recorded costs, four-point rule}} \\
Source & Price & Agents & Scaffolds & Tasks run & Bill paid & Ratio \\
\midrule
SWE-bench Verified, mini-SWE-agent & USD & 35 & 1 & 18.0\% & 21.9\% & 1.22 \\
SWE-bench Verified, OpenHands & token proxy & 7 & 1 & 20.3\% & 23.7\% & 1.16 \\
Terminal-Bench 2.0 & tokens & 10 & 4 & 71.9\% & 77.3\% & 1.08 \\
Terminal-Bench 4.0 & USD & 18 & 4 & 76.2\% & 84.3\% & 1.11 \\
Terminal-Bench 2.1 & USD & 22 & 6 & 95.8\% & 95.3\% & 1.00 \\
\bottomrule
\end{tabular}

\medskip
\begin{tabular}{lrrrrrrrr}
\toprule
\multicolumn{9}{l}{\emph{(b) Stylised cost structures, all test agents, four-point rule: share of the full-benchmark bill (\%)}} \\
Benchmark & Tasks run & Uniform & $\propto$ difficulty & Fail $\times$1.38 & Fail $\times$1.91 & Uncertain $\times$2 & Log-normal & Composite \\
\midrule
Verified (500) & 22.4 & 22.4 & 20.7 & 22.4 & 22.4 & 28.9 & 19.0 & 18.0 \\
Lite (300) & 20.8 & 20.8 & 16.8 & 19.8 & 18.9 & 27.6 & 12.4 & 11.3 \\
CORE (45) & 65.9 & 65.9 & 58.5 & 64.0 & 62.4 & 74.1 & 46.2 & 44.5 \\
$\tau$-bench (50) & 81.7 & 81.7 & 75.3 & 80.4 & 79.2 & 85.9 & 70.8 & 69.1 \\
TB 2.0 (89) & 72.3 & 72.3 & 69.3 & 71.6 & 71.0 & 78.8 & 65.7 & 62.5 \\
\bottomrule
\end{tabular}
\caption{\rev{\textbf{What the stopping rule pays under other cost structures, at a four-point tolerance.} Part (a) uses recorded costs and part (b) uses stylised cost models. Bootstrap intervals are within $\pm$4 points in (a) and $\pm$2 in (b).}}
\label{tab:cost_general}
\end{table}

\subsection{Randomized score estimation and stopping}
\label{sec:active}

Suppose a task on which nearly everyone has succeeded defeats our new agent. We should like to be able to correct our estimate for just such surprises. Yet we may never discover this one if, on the strength of the earlier answers, we are virtually certain to omit the task. There is a simple way of giving ourselves a chance of finding out. We can give every outstanding task a positive chance of being drawn and make a correspondingly large correction on the rare occasions when we draw a task we thought we knew the answer to.

We still use earlier agents to predict the answers and to decide the chances of drawing each task. The error we observe, however, is now the new agent's own, whereas in our usual stopping rule we have to go back to the earlier agents to estimate it. This is an application of model-assisted survey sampling~\citep{sarndal1992model}, related to active statistical inference~\citep{zrnic2024active} and prediction-powered inference~\citep{angelopoulos2023ppi}. We shall use an approximate interval for stopping and see in replay how often it covers.

\paragraph{A single-attempt benchmark.} Just before draw $t$ let us write down our prediction $p_{jt}$ of success for each task in the set $U_t$ still unseen. Even if the prediction were zero or one we would give the task a weight of at least 0.1 in the draw. More precisely we draw $J_t$ from $U_t$ with probabilities $q_{jt}\propto\max\{\sqrt{p_{jt}(1-p_{jt})},0.1\}$. On seeing the answer we can now make the following estimate.

\begin{equation}
 e_t=\frac{1}{N}\left[\sum_{j\notin U_t}Y_{ij1}+\sum_{j\in U_t}p_{jt}
       +\frac{Y_{iJ_t1}-p_{J_t,t}}{q_{J_t,t}}\right].
 \label{eq:active}
\end{equation}
To check the correction, keep the entire record and everything up to the draw fixed. In taking the expectation of the last term in brackets we multiply each possible contribution by just the probability we have divided it by. What is left on summing is $\sum_{j\in U_t}(Y_{ij1}-p_{jt})$, precisely the shortfall in our predictions taken together. Thus even a very poor set of predictions will give a conditionally unbiased $e_t$ for this particular full score. We may now use the answer to revise the posterior for ability.

By the time we have drawn $t$ tasks we have $t$ estimates of the same quantity. We take $\hat s_t=\sum_{r\le t}w_re_r/\sum_{r\le t}w_r$, assigning the weight $w_t=1/v_t$ \emph{before} seeing the answer on draw $t$. For $v_t$ we use the following proxy for the variance.

\begin{equation}
 v_t=\max\left\{\frac{1}{N^2}\sum_{j\in U_t}
       \max\{p_{jt}(1-p_{jt}),0.01\}(q_{jt}^{-1}-1),\;10^{-12}\right\}.
 \label{eq:active-variance}
\end{equation}
The stopping standard error is
\begin{equation}
 \widehat{\mathrm{SE}}_t=
 \sqrt{\max\left\{\frac{1}{\sum_{r\le t}w_r},
 \frac{\sum_{r\le t}w_r^2(e_r-\hat s_t)^2}{(\sum_{r\le t}w_r)^2}\right\}}.
 \label{eq:active-se}
\end{equation}
We insist on 20 draws before we even consider stopping. Thereafter we stop when $1.96\widehat{\mathrm{SE}}_t\le\varepsilon$, with one proviso. Once we have spent 80\% of the runs without satisfying this inequality we might as well finish, and we do so (the completion rule). It would be a mistake to carry the unbiasedness of a single draw over to a ratio with data-dependent weights, let alone to its value when we stop. Nor can we read the ordinary normal interval as a confidence sequence valid at all times. We have no finite-sample assurance of coverage here.

\rev{\paragraph{Repeated attempts.} Let $n_j$ attempts and $s_j$ successes have been observed on task $j$, and write $c_j=(T_j-n_j)/T_j$. A draw selects an unfinished task with $q_j\propto c_j\max\{\sqrt{p_j(1-p_j)},0.1\}$ and reveals one remaining attempt. Equation~\ref{eq:active} becomes
\rev{$e_t=N^{-1}[\sum_j s_j/T_j+\sum_{j:n_j<T_j}c_jp_j+c_J(Y_J-p_J)/q_J]$.}
The variance proxy uses $c_j^2\max\{p_j(1-p_j),0.01\}$ in place of the single-attempt variance term. For this sampling extension, the prediction for a remaining attempt is $(\kappa p_j^{\mathrm{IRT}}+s_j)/(\kappa+n_j)$. The historical agents select $\kappa$ by held-out-attempt log likelihood. This is a count-based prediction update. The rerun-allocation experiments instead use the Gaussian random-effect model of Section~\ref{sec:repeat-irt}.}

\paragraph{Distribution-shift experiments.} For each test agent in Table~\ref{tab:active} we went through the draw 20 times. Besides dividing the agents at random we tried separating them by date and by ability. For the rows headed \emph{later agents} we chose six dates, taking the earliest 50--75\% of submissions up to the date in question for calibration and examining the next 25\%. For ability we sorted on the full pass rate and reserved either the best quarter or the poorest for testing. From the other three quarters we drew 90\% at random for our history, making 30 such draws.

For each procedure we give the mean number of runs and the fraction of replays within tolerance. To see what we owe to the choice of tasks in the present procedure (\emph{randomized}), compare it with \emph{no task parameters}, where we draw uniformly but apply the same test for stopping. For the \emph{default rule} we went back to Section~\ref{sec:stopping}.

\rev{One should be wary of comparing the 108 tasks for the strongest quarter on Verified with the 138 for random splits (115 on Lite). We have changed both the agents under test and those available for calibration, so the difference will not tell us the cost of a shift in distribution. On Verified and Lite about 95--97\% of estimates came within four points across these conditions. For Terminal-Bench we used as many attempts as each agent had on record, 445 being the nominal count only. At the attempt level we obtained 93.4\% coverage in chronological order and 92.5\% for the strongest quarter. For the latter group on CORE we obtained 90.6\%. On the small benchmarks we often went nearly to the end, partly on account of the completion rule.}
\begin{table}[t]
\centering\footnotesize
\setlength{\tabcolsep}{3.5pt}
\begin{tabular}{ll rr rr rr c rr rr rr}
\toprule
& & \multicolumn{6}{c}{$\varepsilon=4$ points} & & \multicolumn{6}{c}{$\varepsilon=2$ points} \\
\cmidrule(lr){3-8}\cmidrule(lr){10-15}
& & \multicolumn{2}{c}{default rule} & \multicolumn{2}{c}{no task parameters} & \multicolumn{2}{c}{randomized} & & \multicolumn{2}{c}{default rule} & \multicolumn{2}{c}{no task parameters} & \multicolumn{2}{c}{randomized} \\
Benchmark & Test agents & runs & met & runs & met & runs & met & & runs & met & runs & met & runs & met \\
\midrule
Verified (500) & random split & 112 & 0.94 & 248 & 0.95 & 138 & 0.97 &  & 191 & 0.81 & 393 & 0.95 & 273 & 0.97 \\
 & later agents & 61 & 0.85 & 250 & 0.95 & 129 & 0.95 &  & 176 & 0.81 & 399 & 0.95 & 261 & 0.95 \\
 & strongest quarter & 61 & 0.95 & 240 & 0.94 & 108 & 0.96 &  & 189 & 0.98 & 394 & 0.95 & 231 & 0.96 \\
 & weakest quarter & 155 & 0.78 & 217 & 0.94 & 153 & 0.95 &  & 200 & 0.68 & 358 & 0.94 & 292 & 0.94 \\
\midrule
Lite (300) & random split & 63 & 0.94 & 180 & 0.95 & 115 & 0.97 &  & 148 & 0.94 & 250 & 0.95 & 196 & 0.98 \\
 & later agents & 60 & 0.88 & 196 & 0.95 & 122 & 0.96 &  & 125 & 0.81 & 265 & 0.95 & 205 & 0.96 \\
 & strongest quarter & 60 & 0.82 & 200 & 0.95 & 129 & 0.95 &  & 157 & 0.77 & 267 & 0.95 & 215 & 0.95 \\
 & weakest quarter & 64 & 0.70 & 134 & 0.95 & 96 & 0.97 &  & 125 & 0.83 & 207 & 0.93 & 172 & 0.97 \\
\midrule
TB 2.0 (89 tasks) & random split & -- & -- & 228 & 0.94 & 141 & 0.95 &  & -- & -- & 360 & 0.95 & 260 & 0.95 \\
 & later agents & -- & -- & 237 & 0.94 & 148 & 0.93 &  & -- & -- & 372 & 0.94 & 273 & 0.94 \\
 & strongest quarter & -- & -- & 225 & 0.94 & 157 & 0.92 &  & -- & -- & 373 & 0.95 & 286 & 0.93 \\
 & weakest quarter & -- & -- & 184 & 0.93 & 121 & 0.94 &  & -- & -- & 322 & 0.93 & 234 & 0.94 \\
\midrule
CORE (45) & random split & 30 & 0.95 & 40 & 0.94 & 38 & 0.98 &  & 38 & 0.97 & 44 & 0.99 & 45 & 1.00 \\
 & strongest quarter & 43 & 0.98 & 42 & 0.95 & 42 & 0.91 &  & 45 & 0.99 & 45 & 1.00 & 45 & 1.00 \\
 & weakest quarter & 25 & 1.00 & 35 & 0.92 & 32 & 0.99 &  & 37 & 1.00 & 41 & 0.93 & 45 & 1.00 \\
\midrule
$\tau$-bench (50) & random split & 41 & 0.97 & 46 & 0.98 & 49 & 1.00 &  & 45 & 0.98 & 49 & 1.00 & 50 & 1.00 \\
 & strongest quarter & 44 & 0.99 & 47 & 0.99 & 50 & 1.00 &  & 48 & 0.98 & 49 & 1.00 & 50 & 1.00 \\
 & weakest quarter & 38 & 0.99 & 45 & 0.95 & 48 & 0.99 &  & 44 & 0.64 & 49 & 1.00 & 50 & 1.00 \\
\bottomrule
\end{tabular}
\caption{\rev{\textbf{The randomized variant of the stopping rule.} Entries are mean runs per test agent and the share of evaluations within $\varepsilon$ (\emph{met}, stated 0.95). On Terminal-Bench 2.0 a run is one attempt, and the default rule is not comparable.}}
\label{tab:active}
\end{table}

\paragraph{Missing history and new tasks.} \rev{Suppose we have just added some tasks to Verified or Lite. We imitated this by withholding all earlier agents' outcomes on a random fraction of the tasks. For a new task we used $(1+s)/(2+n)$, updating the counts as we observed other new tasks and leaving the IRT ability posterior alone on observing these outcomes. In the limiting case where every task is new we predict alike for all remaining tasks and so sample uniformly. For this separate experiment we used ten replays per test agent on the first ten random splits, as distinct from the 30 splits used to study changes in distribution.}

In Table~\ref{tab:active_pool} read \emph{New tasks} on Verified and Lite as the proportion we picked at random for this treatment. Having hidden the historical outcomes we could either do without parameters for the new tasks (\emph{neutral}) or estimate their difficulties on ten agents (\emph{anchor}). For Terminal-Bench we kept all 22 agents of 2.1 under test and varied the release from which we took the parameters, as indicated in the second column.

At the extreme where we knew nothing of any task beforehand we took 250 tasks on Verified and 184 on Lite to obtain four-point coverage of 95\% and 96\% respectively. With some history we could economize (Table~\ref{tab:active_pool}), though we sometimes fell short of the nominal coverage. In interpreting these figures it is worth recalling that we introduced both the floor on the variance and the instruction to finish the test after seeing an earlier version stop too soon on CORE. Both changes are in force here.
\begin{table}[t]
\centering\footnotesize
\setlength{\tabcolsep}{5pt}
\begin{tabular}{lll rr rr}
\toprule
& & & \multicolumn{2}{c}{$\varepsilon=4$} & \multicolumn{2}{c}{$\varepsilon=2$} \\
\cmidrule(lr){4-5}\cmidrule(lr){6-7}
Benchmark & New tasks & Treatment & runs & met & runs & met \\
\midrule
Verified (500) & 0\% & neutral & 137 & 0.97 & 272 & 0.96 \\
 & 10\% & neutral & 147 & 0.96 & 284 & 0.97 \\
 & 10\% & anchor & 153 & 0.95 & 296 & 0.94 \\
 & 25\% & neutral & 165 & 0.96 & 305 & 0.96 \\
 & 25\% & anchor & 168 & 0.94 & 316 & 0.93 \\
 & 50\% & neutral & 194 & 0.96 & 337 & 0.96 \\
 & 50\% & anchor & 194 & 0.93 & 356 & 0.93 \\
 & 100\% & neutral & 250 & 0.95 & 457 & 0.99 \\
\midrule
Lite (300) & 0\% & neutral & 115 & 0.97 & 196 & 0.97 \\
 & 10\% & neutral & 122 & 0.96 & 202 & 0.97 \\
 & 10\% & anchor & 121 & 0.94 & 205 & 0.94 \\
 & 25\% & neutral & 133 & 0.97 & 212 & 0.97 \\
 & 25\% & anchor & 137 & 0.91 & 231 & 0.91 \\
 & 50\% & neutral & 150 & 0.97 & 231 & 0.97 \\
 & 50\% & anchor & 150 & 0.90 & 254 & 0.93 \\
 & 100\% & neutral & 184 & 0.96 & 288 & 1.00 \\
\midrule
TB 2.1 (445 runs) & 2.0 (127 agents) & randomized & 158 & 0.91 & 273 & 0.93 \\
 & 2.1 (16 agents) & randomized & 194 & 0.93 & 306 & 0.94 \\
 & none & no task parameters & 210 & 0.94 & 347 & 0.95 \\
\bottomrule
\end{tabular}
\caption{\rev{\textbf{The randomized variant when the task pool has changed.} \emph{met} is the share of evaluations within $\varepsilon$ (stated 0.95). Appendix~\ref{sec:active} describes the rows and the treatments.}}
\label{tab:active_pool}
\end{table}

\subsection{Which internal validation chooses the penalty strength}
\label{sec:lamrule}

How far can we rely on the historical agents to tell us how strongly to penalize the discriminations?

It is instructive first to choose $\lambda$ with the benefit of hindsight. We tried each fixed value on the same splits, allowing ourselves a fresh choice at 10\%, 20\%, 30\% and 50\% of the tasks. With 130 agents to learn from on SWE-bench Verified we should have chosen the lightest penalty every time. At $\lambda=1$ the errors in order were 2.28, 1.76, 1.49 and 0.95 points, at $\lambda=100$ they were 2.74, 2.05, 1.65 and 0.97. With fewer agents we would generally have increased the penalty as we went along. Our choices would have been 3, 3, 10 and 100 on CORE-bench Hard and 30, 100, 100 and 100 on $\tau$-bench airline. The qualification matters. On Terminal-Bench 2.0 the sequence was 3, 100, 100 and 10. We have no experiment to explain this tendency and found no internal criterion that followed both the variation across benchmarks and that across budgets.

In practice we make the choice once, at a tenth of the tasks. This gives just the choice we should have made on Verified but too small a value at half of Terminal-Bench. Why then keep the budget for validation fixed? Matching it to the intended budget did bring the latter error down from 2.03 to 1.91 points. Substituting score error for log loss alone brought it to 2.02. We tried both changes together as well, and in a fourth trial increased the number of folds from three to ten. Ten folds gave much the same behaviour as three. Every alternative cost us something elsewhere, in one case as much as 0.37 points at 150 tasks on Verified. We have retained the simpler procedure and report the loss on Terminal-Bench as a limitation of what we could learn from these agents.

\paragraph{What the rule selects.} One could easily draw the wrong inference from the first example alone. On Verified all 30 splits give the smallest $\lambda$, just as the sweep would suggest. Yet we get the very same unanimity in favour of the smallest value on the smallest pool (Table~\ref{tab:lambda}). In between, all five values occur on the three intermediate pools. Reading along the grid we have 2, 8, 8, 7 and 5 splits for SWE-bench Lite and 9, 9, 2, 6 and 4 for $\tau$-bench airline. On Terminal-Bench 1.0 the largest value is favoured. We cannot infer the penalty from the size of the pool alone. The variation from split to split with little history accords with the poor agreement between halves reported above.

\begin{table}[t]
\centering\small
\begin{tabular}{lcccccc}
\toprule
& Historical & \multicolumn{5}{c}{Splits choosing $\lambda$} \\
\cmidrule(lr){3-7}
Benchmark & agents & 1 & 3 & 10 & 30 & 100 \\
\midrule
SWE-bench Verified & 130 & 30 & 0 & 0 & 0 & 0 \\
SWE-bench Lite & 63 & 2 & 8 & 8 & 7 & 5 \\
CORE-bench Hard & 49 & 10 & 4 & 7 & 6 & 3 \\
$\tau$-bench airline & 35 & 9 & 9 & 2 & 6 & 4 \\
Terminal-Bench 2.0 & 95 & 27 & 3 & 0 & 0 & 0 \\
Terminal-Bench 1.0 & 15 & 1 & 3 & 7 & 10 & 9 \\
Terminal-Bench 4.0 & 13 & 30 & 0 & 0 & 0 & 0 \\
\bottomrule
\end{tabular}
\caption{\textbf{The penalty strength chosen by internal validation on the historical agents.} Each entry counts the splits that choose that $\lambda$ by held-out log loss. This is the strength used for scoring and stopping. The group-budget rule selects its own strength by its own validation (Appendix~\ref{sec:lamrule}). Test agents do not enter this choice.}
\label{tab:lambda}
\end{table}

\paragraph{Two validation criteria.} There remains the question of what constitutes a good fit on the historical agents. We might judge it by the log loss in predicting outcomes on tasks left undone. Equally, we might ask how often we err in choosing a common task count for ranking a group of agents (Section~\ref{sec:certificate}). In our experiments it made a considerable difference which question we asked.

By the first criterion we obtained better probabilities and scores. But on $\tau$-bench airline, with only 35 historical agents, the fewest of the five design benchmarks, we achieved a reliability of just 0.43 where we had specified 0.95 for the group budget. By the second we obtained 0.77 there and 0.883 on average. For this we gave up 0.33 points in score error on SWE-bench Verified and lost both calibration comparisons with \fluid.

Fortunately we need not settle on one penalty for both purposes. Having used the second criterion to choose $\lambda_{\mathrm{select}}$ for the group budget and task selection, we can fit the parameters again to the very same responses with $\lambda_{\mathrm{score}}$ chosen by log loss. We use this second fit in reporting probabilities and scores. In this split rule both decisions rest entirely on the historical agents.

Of 64 comparisons with \fluid\ we won 48, tied 15 and lost just one, on CORE-bench Hard at nine tasks for AUC. To arrive at 64 we took five random divisions and three divisions by date (settings), two budgets apiece and four measures on the tasks left undone, namely accuracy, AUC for distinguishing passes from failures, Brier score and calibration error. With a single criterion we should have lost two comparisons in one case and five in the other. There was a cost on Terminal-Bench 2.0. At nine tasks the score error went from 4.29 to 4.43 points and at eighteen from 2.94 to 3.01, leaving us still tied with the estimator of \atlas\ on both occasions.

For the group budget one might reasonably ask how well we would have done simply by fixing $\lambda$ at 10. Asking for 0.95 reliability over five design benchmarks and four targets we obtained 0.882 on average and 0.77 in the worst case. By log loss alone we obtained 0.848 and 0.43, by validating the group budget itself 0.883 and 0.77. It is this last choice that we retain for the budget while leaving the scoring to the fit by log loss.

\end{document}